\documentclass[10pt,twocolumn]{article}

\usepackage[margin=1in]{geometry}
\usepackage{amsmath,amssymb,amsthm}
\usepackage{booktabs}
\usepackage{graphicx}
\usepackage{xcolor}
\usepackage{hyperref}
\hypersetup{hypertexnames=false}  \usepackage{microtype}
\usepackage{algorithm}
\usepackage{algpseudocode}
\usepackage{multirow}
\usepackage{bbm}        \usepackage{natbib}     \usepackage{textcomp}

\ifcsname ifanon\endcsname\else\expandafter\newif\csname ifanon\endcsname\fi

\providecommand{\introextra}{}
\providecommand{\conclusionextra}{}
 
\newcommand{\papertitle}{Emptying Input Columns at a Fixed Weight Count: A Pre-Specified Placebo Test in Pruned Transformer Encoders}
\begin{document}

\title{\papertitle \thanks{Code and data: in the arXiv ancillary files; a public repository will follow.}}
\author{Vishwaksena V.\ Dingari\\
  Independent Researcher\\
  \texttt{vishwaksena.dingari@gmail.com}
  \and
  Anthony J. Scriffignano\\  Independent Researcher\\
  \texttt{scriffignana@montclair.edu}  \and
  Narahara C.\ Dingari\\
  Worcester Polytechnic Institute\\
  \texttt{ndingari@wpi.edu}}
\date{}
\maketitle
{\let\thefootnote\relax\footnotetext{The authors used large language model tools to help draft and edit text, write and review code, and search the literature. The authors take full responsibility for the content.}}

\begin{abstract}
Recent work treats input columns that a pruner empties, so that no kept weight reads the input (``channel corruption''), as harmful and designs pruning scores to avoid them.
We test a narrow form of this claim at a fixed kept-weight count per matrix.
One MNLI checkpoint each of DistilBERT, BERT and RoBERTa was pruned to 50--70\% sparsity by magnitude or by Wanda scores (padded calibration) and repaired so that no row or column was empty.
An isolate arm then emptied a random 5\% of each matrix's input columns, 7 to about 1{,}400 times what these pruners empty, and a placebo removed as many approximately score-matched weights elsewhere; both arms had a short, unconverged recovery (96 optimizer steps).
Under a rule fixed in a self-timestamped registration, later edited in place (all deviations reported), 8 of 18 model--selector--sparsity configurations had a mean harm above 1 accuracy point with a 95\% interval above zero, but no lower bound exceeded 1, so harms beyond that margin are not shown.
Post hoc, with seeds as the unit, the mean harm was $+1.17$, $+0.46$ and $+1.31$ points for the three models.
An exploratory follow-up showed that the contrast is a bundle: on attention-output and feed-forward-output matrices, emptying a column also removes a value dimension or hidden neuron and strands the upstream row that writes it, about 2\% of the kept weights.
Reallocating that budget cut the mean harm over all 18 configurations from 0.98 to 0.17 points, in an arm without its own placebo; keeping one weight per chosen column left the harm about unchanged.
A second exploratory follow-up, registered after the dial and the first follow-up had run, applied the isolate, near and placebo arms only to the query, key, value and feed-forward input matrices, where nothing is stranded: averaged over each model's six configurations, emptying the chosen columns rather than leaving each its top weight changed accuracy by less than 0.5 points in every model (95\% intervals), with no consistent sign; all three estimates were positive, but no interval excluded zero.
Because equal kept counts can hide unequal usable counts, we recommend that pruning controls report kept weights in units read by no weight or by one.
\end{abstract}
 
\section{Introduction}
\label{sec:intro}

Pruning removes weights to shrink a model and, where hardware or kernels exploit the sparsity, to cut its
compute~\citep{hoefler2021sparsity}. Unstructured pruners keep the weights with the highest scores, and at moderate sparsity some rows or columns of a
weight matrix lose every kept weight. Several lines of work treat such emptied units as harmful.
\citet{zhang2024ria} call an emptied input or output channel \emph{channel corruption}, report that Wanda empties about
10\% of the input channels (around 500 of 5{,}120) in some layers of large language models, and design their metric to
avoid it. Other methods keep at least one connection per neuron by construction~\citep{dai2019grow,balwani2022timp},
post-training work ties collapse in a small convolutional network to filters that lose every
input~\citep{biswas2026starvation}, and work on pruning at initialization ties accuracy to the number of active nodes
and input-output paths~\citep{patil2021phew,pham2023npb}.

These observations mostly compare masks that differ in several ways at once: which weights they keep, how many each
layer keeps, and how many units they empty. We hold the number of weights each matrix keeps fixed. Starting from one pruned and repaired mask, in
which no row or column is empty, an \emph{isolate} arm empties a random 5\% of the input columns of every weight matrix
and a \emph{placebo} arm removes the same number of weights, with approximately matched scores, outside those columns;
both keep exactly the same number of weights in every matrix. We call this design the \emph{dial}. The 5\% dose, the largest of a registered grid (0.5 to 5\%), is a
stress test, not a typical mask: it asks whether emptying can cost accuracy when many columns are cut, not what these
pruners empty on their own. In a post hoc count before repair, magnitude pruning empties 2 to 12 input columns per model and sparsity
on these encoders and Wanda 6 to 594, against 2{,}064 or 4{,}128 in the dial. The setting is three MNLI encoders after
a short recovery, not the large language models of \citet{zhang2024ria}.

We fixed the decision rule, a 1-point margin and the sample sizes in a self-timestamped registration before any
confirmatory outcome was read. The registration is a dated tag in our private repository; no coded threshold changed
afterwards, but its text was later edited in place and RoBERTa was cut from 137 to 17 seeds for cost
(Appendix~\ref{app:registration} gives a dated record). We therefore call the rule pre-specified and treat the study as
confirmatory only for the registered contrast. Under that rule, 8 of 18 model--selector--sparsity configurations had a
mean harm (placebo minus isolate accuracy) above 1 point with a 95\% interval above zero, enough for the registered
verdict \emph{flip}. The rule filters on the mean, not on the lower bound: no lower bound exceeded 1, a Holm correction for testing 18 configurations,
which the registration did not apply, keeps 5 of the 8, and the rule reads \emph{flip} in 39 to 57\% of simulations when every true harm is 0.8 points
(Section~\ref{sec:dial}). The result is evidence of a positive harm, not of a harm above the margin. BERT never
qualified.

The isolate arm is not a pure test of emptying. On the query, key, value and feed-forward input matrices an emptied
column is still carried by the residual stream. On the attention output projection and the feed-forward output it is
not: emptying column $j$ removes a value dimension or a hidden neuron from the network and leaves row $j$ of the
upstream matrix, the weights that write unit $j$, kept but unread. About 2\% of the isolate arm's kept weights are
\emph{stranded} this way and none of the placebo's. A follow-up, registered after the verdict and exploratory with
respect to it (Section~\ref{sec:dial-r1}), added an arm that also empties those rows and spends their budget elsewhere
(\emph{usable}) and an arm that keeps one weight in each chosen column (\emph{near}). Reallocation cut the mean harm over
all 18 configurations from 0.98 to 0.17 points, but this arm has no placebo of its own and already beats the isolate arm
before any recovery step. Keeping one weight per column left the harm about where it was. Post hoc, the accuracy gained
by reallocation is about what the sparsity curve assigns to 2\% of the kept weights; on all nine Wanda configurations the dial harm exceeds
that amount, and on the seven magnitude configurations with a positive harm, harm and amount agree within about a
factor of two. The dial contrast thus bundles emptying,
concentrated removal and stranding, and our data do not show that emptying matters by itself.
A second exploratory follow-up, registered after the dial and the first follow-up had run (Section~\ref{sec:dial-r2}),
applied the arms only to the query, key, value and feed-forward input matrices, where nothing is stranded; there,
averaged over each model's six configurations, emptying a column rather than leaving it one weight changed accuracy
by less than 0.5 points in every model (95\% intervals), with no consistent sign, while the placebo contrast kept a
positive point estimate in all three models.

\paragraph{Contributions.}
\begin{itemize}
  \item \textbf{A pre-specified, score-matched placebo test of input-column emptying} at a fixed per-matrix weight
  count on three encoders, two selectors and three sparsities, with absolute accuracies, the rule's operating
  characteristic and every deviation from the registration reported (Section~\ref{sec:dial},
  Appendix~\ref{app:registration}).
  \item \textbf{An exploratory decomposition of the contrast} (Section~\ref{sec:dial-r1}): output-side column cuts
strand about 2\% of kept weights; summed over configurations, reallocating them plausibly accounts for much of the magnitude harm, while most of the Wanda harm remains; an exploratory, registered residual-only dial, where nothing is stranded, finds no consistent sign for emptying a column rather than leaving it one weight, with each model's 95\% interval, averaged over its configurations, inside $\pm0.5$ points (Section~\ref{sec:dial-r2}); we name
  two further arms, not run, that would help separate the remaining mechanisms (Section~\ref{sec:limitations}).
\item \textbf{A reporting recommendation for pruning controls} that impose structured removals: report the kept
  weights in units that nothing reads and in units that only one weight reads before attributing a gap to which units a
  mask empties.
\end{itemize}
\introextra
 \section{Related Work}
\label{sec:related}

\paragraph{Emptied units in pruned networks.}
Magnitude pruning keeps the largest weights and retrains~\citep{han2015deep,zhu2018prune,frankle2019lottery} and is a strong Transformer baseline~\citep{gale2019state} (survey: \citealp{hoefler2021sparsity}); for large
language models, SparseGPT~\citep{frantar2022sparsegpt} and Wanda~\citep{sun2023wanda} prune from calibration data at a
user-chosen sparsity. Such masks can empty whole rows or columns. \citet{zhang2024ria} call this channel corruption,
report that Wanda corrupts about 10\% of the input channels (around 500 of 5{,}120) in some layers, and propose a relative-importance score
that avoids it. At the scale of layers, SNIP~\citep{lee2019snip} can disconnect whole layers, which
SynFlow~\citep{tanaka2020synflow} was designed to prevent, and magnitude pruning lowers how much of its nonlinearity a layer uses, which an entropy-guided unstructured pruner exploits to make whole layers linear and remove them~\citep{liao2024layercollapse}. Other methods keep at least one input and one output connection per
neuron~\citep{dai2019grow} or reserve a spanning tree per layer~\citep{balwani2022timp}; at initialization, reshuffling a mask within each layer, which keeps each layer's count, raises the number of connected neurons and often accuracy~\citep{patil2021phew}, and at a fixed total weight count wider random sparse networks perform better~\citep{golubeva2021wider}, although good masks balance connected neurons against input-output paths~\citep{pham2023npb}. Random masks at initialization get an edge added to each neuron left with no input or output~\citep{gadhikar2023random}, sparse training can remove neurons left without connections together with their remaining links~\citep{zhang2024cht,zhang2025brain}, all-alive pruning targets damaged tickets at extreme sparsity~\citep{kim2023allalive}, and concurrent work scores weights by their contribution to the algebraic connectivity of consecutive layers~\citep{sun2026fiedler}.
Post-training work ties collapse in a two-layer convolutional detector to first-layer filters that lose every input, through normalization statistics that recalibration repairs~\citep{biswas2026starvation}, or preserves information flow with
expander graphs~\citep{bazarbachi2025eggs}, and a training-time regularizer keeps structured-pruned networks connected
from input to output~\citep{connect2025}.
Most of these studies compare masks that also differ in how many weights each layer keeps. The per-layer shuffles of \citet{patil2021phew} and \citet{pham2023npb} are the closest precedent: they hold that count but change which weights are kept, do not match their scores, and prune at initialization before training to convergence, whereas we prune a trained checkpoint and give it a short recovery. Our dial holds each matrix's count fixed and approximately matches removal scores; its arms still differ in where the removals concentrate and, as
Section~\ref{sec:dial-r1} shows, in how many kept weights stay usable. Encoder pruning with recovery training, by movement
scores~\citep{sanh2020movement}, second-order scores~\citep{kurtic2022obert} or lottery-ticket
rewinding~\citep{chen2020bertlottery}, compares masks at a matched nominal sparsity, as we do. At a fixed kept count, emptying a group of input columns is a
structured removal and the placebo an unstructured one; coarse-grained sparsity is harder to keep accurate than fine-grained sparsity, although it can reach similar sparsity without loss~\citep{mao2017regularity}, while BERT tolerates 30--40\% weight pruning~\citep{gordon2020compressing} and the removal of many attention heads~\citep{michel2019sixteen,voita2019heads,prasanna2020lottery}, and many of its neurons are redundant~\citep{dalvi2020redundancy}.
The dial measures this structured-versus-spread gap against a score-matched placebo.

\paragraph{Effective sparsity.}
\citet{vysogorets2023connectivity} show that weights on no path from input to output inflate a mask's apparent density,
and that comparing pruning methods at their nominal sparsity can mislead, most at high sparsity; \citet{zhang2024sparsest}
likewise find that pruners leave disconnected paths whose nonzero weights add nothing to the network's expressivity. The stranded weights of
our follow-up are a small, structured instance inside one block: about 2\% of the kept encoder-body weights become unread when 5\%
of the output-side input columns are emptied. Structured pruners already treat such pairs as coupled: filter pruning removes a filter together with the matching input channel of the next layer~\citep{li2017filters}, DepGraph~\citep{fang2023depgraph}
and LLM-Pruner~\citep{ma2023llmpruner} group the parameters that must be removed together, and \citet{kwon2022fast}
remove attention heads and feed-forward filters as units. Stranding is the unstructured counterpart, in which a mask
empties one side of a coupled pair and keeps the other. \citet[Appendix~M]{frankle2021missing} already checked whether their count-matched shuffles differ in effective
parameter count and found that shuffling restores only a small fraction of parameters at the sparsities they study. In our dial,
on trained encoders, the difference is about 2\% of the kept weights; our contribution is to show how it
enters a placebo-controlled comparison that was designed to hold the count fixed.

\paragraph{Controls and registration.}
Randomly rearranging a pruning method's kept weights within each layer at initialization often preserves the pruned network's accuracy~\citep{su2020sanity,frankle2021missing}, training a pruned architecture from scratch often matches fine-tuning it~\citep{liu2019rethinking}, and random masks at well-chosen layer-wise ratios can match dense networks in sparse training~\citep{liu2022random}, which shows how much of a method's effect comes from per-layer counts rather than which weights it keeps. Ablating single units against random-direction controls~\citep{morcos2018single} and remove-and-retrain benchmarks~\citep{hooker2019roar} likewise compare a targeted removal with a matched one; without standardized benchmarks and metrics pruning results are hard to
compare~\citep{blalock2020state}.
Our placebo is a control of that kind for a structured removal: it keeps each matrix's count and matches the removed
scores. The follow-up adds a usable-count arm after we found that equal kept counts can differ in usable weights.
Pre-registering the rule, margin and sample size before the confirmatory data follows proposals to bring pre-registration to machine
learning~\citep{bertinetto2021prereg,hofman2023prereg}; outside machine learning a pre-registration is usually a time-stamped plan in a third-party registry~\citep{nosek2018prereg}, whereas ours is self-timestamped (Appendix~\ref{app:registration}), as is a recent program that committed compression predictions to version control before any pilot data~\citep{lu2026prereg}.

We do not study target-free sparsity selection~\citep{wang2025emp} or layer-wise
allocation~\citep{lu2024alphapruning,yin2024owl}.
 \section{Setup}
\label{sec:method}

\paragraph{Isolated units.}
For a linear layer $y = Wx + b$ with $W \in \mathbb{R}^{m \times n}$, a mask empties row $i$ when it removes every
weight that writes output unit $i$, and empties column $j$ when it removes every weight that reads input unit $j$. We
call such a unit \emph{isolated} in that matrix. With row $i$ empty the unit's pre-activation reduces to its bias; with
column $j$ empty the layer ignores input $j$.

\paragraph{Where an emptied column goes.}
In a Transformer block the query, key, value and feed-forward input matrices read the residual stream, so an input
column they ignore is still carried forward by the skip connection and read by other matrices. The attention output
projection reads the concatenated head outputs, and the feed-forward output reads the hidden units; neither input has a
skip path. Emptying column $j$ there leaves row $j$ of the upstream value or feed-forward input matrix kept but unread:
those weights still count toward the kept total and contribute nothing. We call them \emph{stranded}: a kept weight
$W^{\mathrm{up}}_{jk}$ of the value or feed-forward input matrix is stranded when column $j$ of the matrix that reads
its output is empty. Its output reaches only emptied columns, so it also receives zero gradient during recovery
training. \citet{vysogorets2023connectivity} count weights on no path from input to output as inactive and define
effective sparsity as the fraction of weights that are pruned or inactive; stranded weights are inactive in that sense.

\paragraph{Selectors and repair.}
Each encoder matrix is pruned to sparsity $s$ by weight magnitude, or by the Wanda score
$|W_{ij}|\,\lVert x_j\rVert_2$~\citep{sun2023wanda} with per-row budgets, computed by our implementation from 128 WikiText-2~\citep{merity2017pointer} sequences (the first 128 training lines longer than 50 characters) passed through the dense checkpoint (padded or truncated to 128 tokens; padding positions enter the
norms). Appendix~\ref{app:p1} validates the official Wanda code on language models, not this encoder implementation. The mask is then repaired so that no neuron is isolated: each emptied row or column gets back
its highest-scoring weight, and as many of the lowest-scoring kept weights are removed elsewhere in the matrix (on Wanda, from
the same row) without emptying another row or column, so the kept count, and on Wanda each row's count, is unchanged. The repaired mask is
the starting point of every arm in Section~\ref{sec:dial}; the repair is a control device, not a proposed pruning method.
 \section{Results}
\label{sec:experiments}

Intervals are 95\% paired Student-$t$ intervals over seeds and do not include dev-set sampling noise; hardware and
reproducibility details are in Appendix~\ref{app:impl}.
 \subsection{The pre-specified dial}
\label{sec:dial}

\paragraph{Question.}
Does emptying input columns cost accuracy when each matrix keeps the same number of weights?
Pruning normally changes which weights are kept and how many neurons end up isolated at the same time.
The dial holds each matrix's kept count fixed, approximately matches the scores of the removed weights (Appendix~\ref{app:registration}, deviation (vii)), and varies where the removals fall:
concentrated in a chosen group of input columns, which are cut off, or spread outside them. Section~\ref{sec:dial-r1} shows that this also changes how many kept weights stay
usable.

\paragraph{Design.}
For every \texttt{nn.Linear} weight matrix in the encoder body (biases are not pruned; the classification head path stays dense), we first prune
to sparsity $s$ with magnitude or Wanda scores (Wanda's activation norms come from 128 WikiText-2 lines padded to 128 tokens, padding positions included; Appendix~\ref{app:impl}) and then repair the mask so that no neuron is isolated. From this
repaired mask we build two arms with exactly the same number of kept weights.
\emph{Isolate} removes every kept weight of a random group $G$ of input columns (a dose of 5\% of the columns,
drawn per matrix and seed) and refills the same number of the best-scoring pruned weights outside $G$ (on Wanda, within the same row); exactly the
columns in $G$ become isolated.
\emph{Placebo} removes the same number of kept weights outside $G$, matched to the score distribution of the
isolate arm's removals, and adds the same refills; no neuron becomes isolated.
Each arm is fine-tuned for 3 epochs on 1{,}000 MNLI training examples (AdamW with PyTorch defaults, constant learning rate $2\times10^{-5}$, no warmup, batch 32 with the last batch of each epoch holding 8, so 96 optimizer steps in all, dropout on,
masks held fixed; accuracy is taken after the last epoch, with no checkpoint selection) and evaluated on the 9{,}815 MNLI matched-dev examples. A seed fixes $G$, the training subset, the data order and dropout, identically in both arms; the same seed also gives every selector and sparsity of a model the same training subset and, matrix by matrix, the same $G$, and gives all three models the same training subset and, for the matrix at the same position, the same $G$, so per-seed harms are correlated across configurations (mean pairwise correlation 0.78 within DistilBERT, 0.30 within BERT, 0.40 within RoBERTa, 0.18 across models); within a seed the smaller doses use a prefix of the same random column order. Harm is placebo accuracy minus isolate accuracy in points, paired by
seed, so a positive harm means the isolate arm scored lower. The checkpoints were already fine-tuned on MNLI; the 1{,}000
examples are a small recovery budget after pruning. Lower doses (0.5, 1 and 2\%) were run for the dose-response check,
2{,}661 runs in all. A positive control that zeroes the classifier head collapsed in all 18 model--selector--sparsity
configurations. Post hoc, the 5\% dose is 7 to about 1{,}400 times the number of columns these pruners empty before repair at the
same sparsity (Appendix~\ref{app:posthoc}).

\paragraph{Registered rule.}
Fixed before any confirmatory-seed outcome was read; of the pilot (seeds 0--4) only the sizing lines (paired spreads) and positive controls were read (code \texttt{flip.py}; a self-timestamped registration, see deviation (v)): a model--selector--sparsity
configuration qualifies if, at the 5\% dose, its mean harm exceeds the 1-point margin, its 95\% paired $t$-interval excludes
zero, and the mean harm at 5\% exceeds the mean harm at the lowest nonzero dose (0.5\%). This dose term is the registration's ``seed-mean harm rises from the lowest nonzero dose to the 5\% dose'' applied as an endpoint comparison (Table~\ref{tab:absolute} gives both means); post hoc, the stricter reading that harm rises at every dose drops two qualifiers and the verdict is still \emph{flip} (Section~\ref{sec:limitations}). The rule is a filter on the mean plus a test against zero, not a superiority-by-margin test, which would require the lower bound to exceed 1. The verdict is \emph{flip} if at least two models
qualify at the same sparsity, \emph{no effect} only if every configuration's interval
lies inside $\pm1$, and \emph{inconclusive} otherwise. Models: DistilBERT~\citep{sanh2019distilbert}, BERT~\citep{devlin2019bert} and RoBERTa~\citep{liu2019roberta}, one MNLI~\citep{williams2018mnli} checkpoint each; magnitude and Wanda; sparsities
50, 60 and 70\%.

\begin{figure}[t]
\centering
\includegraphics[width=0.85\columnwidth]{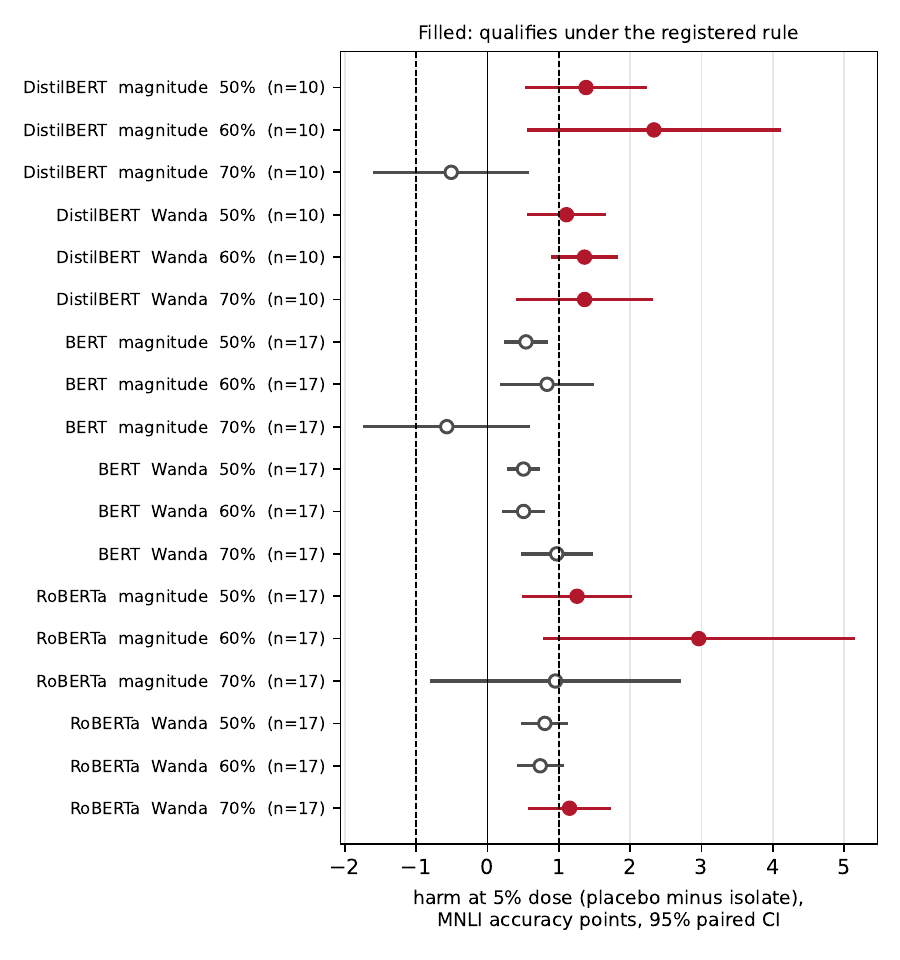}
\caption{Registered isolation dial: harm at the 5\% dose (placebo minus isolate fine-tuned MNLI accuracy, points)
with 95\% paired intervals, for every model, selector and sparsity. Filled: the configuration qualifies under the registered
rule. Dashed lines: the $\pm1$-point margin. $n$ is the number of seeds.}
\label{fig:dial}
\end{figure}

\paragraph{Margin.}
We fixed the margin at 1 MNLI accuracy point before any dial data. This margin matches the band used to accept each
checkpoint's dense accuracy against its reported value; it is not the uncertainty of the paired difference.
``Beyond the margin'' in this paper means the mean harm is above 1 point and its interval excludes zero; it does not mean that the true harm is shown to exceed 1. The margin is a convention,
not a derived threshold; Figure~\ref{fig:dial} shows every interval so a
reader can apply another margin.

\paragraph{Registered result.}
The verdict is \emph{flip} (Figure~\ref{fig:dial}). After the registered recovery (3 epochs on 1{,}000 examples, not converged), the arm that empties 5\% of each matrix's input columns scored below the approximately score-matched placebo by a mean harm above the 1-point margin, with a 95\% interval excluding zero and more harm at 5\% than at 0.5\%, on 8 of the 18 configurations, all DistilBERT or RoBERTa, with at least one selector at each of 50, 60 and 70\% sparsity; at 70\% only DistilBERT and RoBERTa with Wanda qualify. No $t$-interval lower bound clears 1 point (the highest is $+0.92$, DistilBERT with Wanda at 60\%). Because a configuration qualifies on its mean, the rule does not separate harms just below the margin from harms above it: post hoc, it reads \emph{flip} in 39 to 57\% of simulations when every true harm is 0.8 points (depending on how the correlation between configurations is modeled; Appendix~\ref{app:posthoc}). The flip therefore does not show harms above the 1-point margin on the qualifying configurations. Per configuration, the qualifiers do not all survive a multiplicity correction: with Holm over the 18 configurations, which the registration chose not to apply and which adjusts only the interval condition, not the margin, 5 of the 8 qualifiers keep an adjusted $p$ below 0.05 for harm $\neq 0$, and two models qualify together only at 50\% (Appendix~\ref{app:absolute}). The verdict itself needs no such correction against zero harm: the simulation in Appendix~\ref{app:posthoc} returns \emph{flip} with probability 0.002 to 0.004 when no configuration is harmed. BERT does not qualify: its means stay under 1 point,
although five of its six means are positive with intervals excluding zero, and two of those intervals extend above 1
(magnitude at 60\%, Wanda at 70\%); the other three (magnitude at 50\%, Wanda at 50 and 60\%) lie wholly inside $\pm1$,
the only configurations in the study that meet the registered no-effect condition. The absolute accuracies matter for reading the 70\% rows. Magnitude at 70\% leaves the isolate and placebo
arms far below dense (accuracies of about 44 to 48\% for DistilBERT and BERT), and RoBERTa near the 35.45\% majority class (placebo
37.03, isolate 36.08), so that configuration's $+0.95$ $[-0.79,+2.69]$, compatible with no loss and with a loss above 1 point,
says little about isolation; the Wanda arms at 70\% stay between 67 and 74
points.

\paragraph{Post-hoc reading.}
Post hoc, averaged over each model's six configurations with seeds as the unit, which accounts for the shared seeds, the harm is $+1.17$ $[+0.33,+2.01]$ points for DistilBERT, $+0.46$ $[+0.12,+0.81]$ for BERT and $+1.31$ $[+0.64,+1.98]$ for RoBERTa. Exploratory (not registered): per-seed harms are right-skewed, with the median below the mean on every qualifier. Sixteen of the 18 means are positive; the two negative ones (magnitude at 70\% on DistilBERT and BERT) have intervals that include zero. Fifteen of the 18 registered intervals lie wholly above zero (all but magnitude at 70\%), a count that is not independent because the configurations share seeds. Across the 18 configurations the mean harm correlates with the placebo's own loss against the repaired mask (Table~\ref{tab:absolute}; Pearson $r = 0.49$, and $0.72$ without the three magnitude configurations at 70\%), so, descriptively, the harm is larger where moving the budget costs the placebo more; on the 16 configurations with a positive harm, the harm is 0.29 to 1.06 times the placebo's own loss (Appendix~\ref{app:revision}). Mean harm is larger at the 5\% dose than at 0.5\% on 16 configurations but rises at every step on only 9 (Appendix~\ref{app:revision} lists all four doses). Which selector carries the result changes with sparsity
(magnitude for RoBERTa at 50 and 60\%, Wanda for both models at 70\%); this pattern is descriptive and was not
registered. Before recovery training the contrast falls on partly different configurations, including BERT with Wanda at $+1.53$ to $+2.68$ points (Appendix~\ref{app:contrasts}); the registered verdict concerns the harm that remains after this short recovery, an early-recovery harm. Appendix~\ref{app:posthoc} gives the other post-hoc checks (full operating characteristic, heterogeneity, seed effects and correlations, outlier-dimension hits, per-epoch harm, bootstrap and Wilcoxon versions of the test, dose ranks, and repair at the pruners' own dose). Section~\ref{sec:dial-r1} tests what accompanies the qualifiers' harm.

\paragraph{What the dial does and does not show.}
The dial empties input columns within one matrix (Section~\ref{sec:method} says where an emptied column goes, and
Section~\ref{sec:dial-r1} tests what that implies). On the query, key, value and feed-forward input matrices this is per-matrix isolation: the skip connection still carries the emptied residual dimension to other matrices. On the attention-output and feed-forward-output matrices (192 of the 344 chosen columns per layer) it is also structured removal from the network: emptying column $j$ removes dimension $j$ of one head's value output (attention output) or intermediate neuron $j$ (feed-forward output) from the network, and strands the upstream row that writes it. Structured encoder pruners remove feed-forward intermediate neurons, together with attention heads, as units by design~\citep{lagunas2021block,xia2022cofi}. The comparison is isolate against placebo; it does not test the repair step itself. Scope is stated in Section~\ref{sec:limitations}.

\paragraph{Deviations.}
Appendix~\ref{app:registration} states each deviation in full, with a dated record. The three that matter most for
reading the verdict: RoBERTa was cut from 137 to 17 seeds for cost after collection began and before any dial result was
read, so it is underpowered and \emph{no effect} became unreachable on five magnitude configurations; the registration is
self-timestamped, and after the dial ran its rule text, including the literal sign of the rule line and the stated
consequence of a flip, was edited in place without the dated amendment its own rules require (the code and the margin
did not change); and the placebo's score match is approximate, on Wanda in the direction that favors a positive harm. The
two language models of the registration were dropped before the test because their registered sample sizes were
unaffordable, and the positive control (a zeroed classifier head) checks the pipeline, not the test's sensitivity to body
pruning. Under the registered consequence, the flip means that the isolate arm as implemented, emptying residual-read
columns and removing 5\% of value dimensions and intermediate neurons, costs accuracy in the regime tested; Section~\ref{sec:dial-r1} examines what that bundle contains.

\subsection{Follow-up registered after the dial verdict (exploratory)}
\label{sec:dial-r1}

\paragraph{Motivation (written into the follow-up registration).}
Two features of the dial could favor a positive harm and were not controlled. Emptying an input column of an attention output projection or a feed-forward output leaves the matching upstream row kept and unread, so an equal kept count is not an equal usable count. The isolate arm also concentrates its removals in the chosen columns, while the placebo spreads them. The follow-up was designed to test both; Section~\ref{sec:limitations} says what it could not separate. The dial's flip stands as the pre-registered result whatever this follow-up shows. The follow-up is post hoc relative to the dial; we quote its registered headline sentences and qualify each below, and Appendix~\ref{app:registration} gives its deviations and post-hoc steps.

\begin{figure*}[t]
\centering
\includegraphics[width=0.9\textwidth]{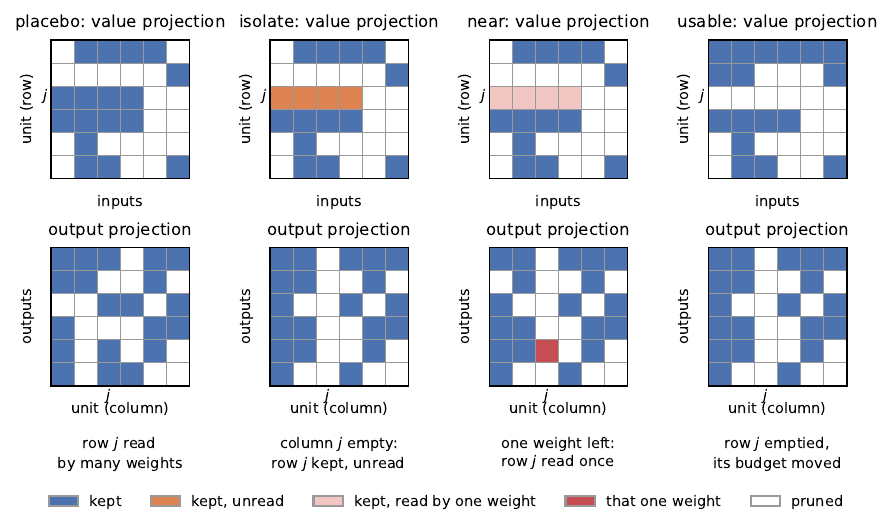}
\caption{Schematic (toy matrices, not data) of one chosen unit $j$: the value projection writes unit $j$ (row $j$) and the attention output projection reads it (column $j$); the feed-forward pair works the same way. Emptying column $j$ leaves row $j$ kept but unread (isolate); keeping one weight leaves it read once (near); the usable arm also empties row $j$ and moves that budget elsewhere in the same matrix; the placebo spreads its removals outside the chosen columns.}
\label{fig:r1strand}
\end{figure*}

\paragraph{Design.}
The follow-up uses the same 18 configurations and seeds, at the 5\% dose only. Five arms: the original isolate and placebo, rerun in the same session; an isolate arm that then empties the stranded upstream rows and restores that count outside them (\emph{usable}); an arm that leaves each chosen column its single highest-scoring kept weight and refills the rest (\emph{near}); and a score-matched placebo for that near arm. The usable arm and the placebo then have equal usable counts; the isolate arm has about 2\% fewer. On Wanda the upstream refill keeps the matrix count and drops the per-row counts, because the rows are emptied on purpose. The usable arm refills by the same rule as the isolate arm (the best-scoring pruned weights outside the chosen columns and the emptied rows), and the placebo carries exactly the isolate arm's refills; the usable arm's second step, which removes the stranded rows whole and refills that count matrix-wide, has no counterpart in the placebo. One positive control per configuration and one dense run per model bring the total to 1{,}341 runs, all with status ok. MNLI is pinned to the GLUE~\citep{wang2019glue} copy \texttt{nyu-mll/glue}, revision \texttt{bcdcba79d07bc864c1c254ccfcedcce55bcc9a8c}. Each contrast is the first arm's accuracy minus the second, in points; Table~\ref{tab:r1ci} gives every contrast with its interval. In the archive the usable, near and near-placebo arms are named \texttt{isolate\_usable}, \texttt{near\_isolate} and \texttt{placebo\_near}. Table~\ref{tab:r1arms} lists the arms and contrasts, and Figure~\ref{fig:r1strand} draws what each does to one chosen output-side column and the upstream row it reads.

\begin{table*}[t]
\centering
\footnotesize
\setlength{\tabcolsep}{3pt}
\caption{Follow-up arms and contrasts. ``Chosen columns'' are the dial's random 5\% of each matrix's input columns. Every arm keeps each matrix's number of weights. Contrasts are first arm minus second, in accuracy points.}
\label{tab:r1arms}
\begin{tabular}{p{0.14\textwidth}p{0.55\textwidth}p{0.22\textwidth}}
\toprule
Arm & What it removes from the repaired mask & Upstream rows left unread \\
\midrule
isolate & every kept weight in the chosen columns & yes (out-proj, FFN-out) \\
placebo & the same number of score-matched weights, spread outside the chosen columns & no \\
usable & as isolate, then also the upstream rows the emptied columns strand; that count is refilled elsewhere & no \\
near & all but the highest-scoring kept weight of each chosen column & read by one weight \\
near placebo & score-matched to near's removals, spread outside the chosen columns & no \\
\midrule
\multicolumn{3}{l}{$R$ = placebo $-$ isolate (the dial); $U$ = placebo $-$ usable (primary); $N$ = near placebo $-$ near;} \\
\multicolumn{3}{l}{$E$ = near $-$ usable; $S$ = usable $-$ isolate.} \\
\bottomrule
\end{tabular}
\end{table*}

\paragraph{Rule.}
Beyond the margin is as in Section~\ref{sec:dial}, with no dose term. The primary contrast $U$ is placebo minus usable, with three registered outcomes: \emph{survives}, configurations from two models beyond the margin at one sparsity; \emph{explained}, no configuration beyond and each of six powered qualifiers with an upper bound below 1; \emph{mixed}, anything else; $N$ and $E$ use the same rules, labeled concentration / no concentration / mixed and emptying / no emptying / mixed. The six are the eight dial qualifiers except DistilBERT and RoBERTa with magnitude at 60\%, whose dial 95\% half-widths were above 1 point (1.75 and 2.16). These rules are one-sided: they require an upper bound below 1 but no lower bound, so ``explained'' or ``no emptying'' does not rule out large negative contrasts. $N$, near placebo minus near, was registered as the harm of concentration with no column emptied, and $E$, near minus usable, as the harm of emptying beyond concentration, with the caveat that usable also rewrites the upstream rows and, on Wanda, drops per-row counts. $S$, usable minus isolate, is secondary and has no headline. Replication requires the rerun's lower bound above zero on at least six of the eight qualifiers. Holm over the 18 configurations of a contrast is secondary.

\paragraph{Result.}
The registered labels are $U$ mixed, $N$ concentration and $E$ no emptying (Table~\ref{tab:r1}). The registration fixed one sentence per label: for $U$, ``matching usable counts leaves harm in some pairs''; for $N$, ``concentrating removals in a few columns harms even when no column is emptied''; for $E$, ``emptying adds nothing measurable beyond concentration at this margin''. We qualify each below: no $U$ configuration is beyond the margin, $N$ does not isolate concentration, and $E$ is not evidence about emptying. The labels name contrasts, not identified mechanisms, so we describe the arms directly; Table~\ref{tab:ident} lists what each contrast changes. The rerun of the dial contrast, $R$, equals the dial harm on every configuration, and every rerun isolate and placebo accuracy is bit-identical to the dial's: a determinism check, not a replication. $N$ meets the registered two-model condition at 50\% (DistilBERT and RoBERTa), at 60\% for the same two models and at 70\% for Wanda on all three, including BERT at $+1.01$ $[+0.48,+1.53]$, which gives it its label.

\emph{Reallocating the stranded budget helps.} The usable arm scores above the isolate arm on all 18 configurations ($S>0$, intervals excluding zero on 16), and no $U$ mean exceeds 1 point. Over all 18 configurations the mean contrast falls from 0.98 points under $R$ to 0.17 under $U$ (1.61 to 0.63 on the eight qualifiers, which were selected on $R$, a selection that also inflates their $U$). Only one of the six qualifiers with dial half-widths below 1 point (RoBERTa magnitude at 50\%) has a $U$ upper bound below 1, so equivalence is not shown and the label is mixed. Nine configurations, seven of them Wanda, keep a positive $U$ under 1 point with an interval excluding zero. On three magnitude configurations the usable arm scores above the placebo with an interval wholly below zero (BERT at 60 and 70\%, DistilBERT at 70\%; largest BERT at 70\%, $-2.59$ $[-4.05,-1.13]$). The usable arm is therefore not neutral: its second step removes whole upstream rows and refills that count matrix-wide, which the placebo does not, and on Wanda it drops per-row counts. The isolate arm records 262{,}513 to 890{,}170 stranded kept weights per run, 2.06 to 2.11\% of its kept body weights; the other four arms record zero.

\emph{Keeping one weight per chosen column does not help.} The near arm scores about the same as the isolate arm: near minus isolate lies between $-0.15$ and $+0.50$ points on every configuration (RoBERTa magnitude at 60\%: isolate 58.91, near 59.11, usable 61.85, placebo 61.87), and $N$ is within 0.3 points of $R$ in point means on 17 of 18 configurations, a tolerance chosen after the run, although the interval of $N-R$ fits within $\pm0.3$ on only 7. In the near arm the upstream row behind each chosen output-side column is still read, by one weight, where the placebo leaves its repaired readers in place, so $N$ does not separate concentration from this near-stranding. $E$, near minus usable, is negative on all 18 configurations and largely mirrors $S$ ($E = (\text{near}-\text{isolate}) - S$); it does not isolate emptying. The registered rules for $U$ and $E$ are one-sided (an upper bound below 1, no lower bound), so ``explained'' or ``no emptying'' would not have ruled out large negative contrasts; a two one-sided test~\citep{lakens2017equivalence} would.

\paragraph{Before recovery and against the sparsity curve (post hoc).}
Two descriptive checks on the stored runs (Appendix~\ref{app:revision}) sharpen this reading. First, before any recovery step the usable arm already scores above the isolate arm on all 18 configurations (mean $S$ $+1.01$ points, intervals excluding zero on 15), so its advantage is not only that stranded weights receive no gradient during recovery. Second, the accuracy that about 2.1\% of the kept weights is worth can be read off the repaired mask's accuracy across sparsity: at the local slope it is 0.12 to 0.59 points on Wanda and 0.37 to 2.55 points on magnitude, and $S$ is of that size on both selectors (0.15 to 0.73 on Wanda, 0.25 to 2.94 on magnitude). On Wanda the dial harm $R$ exceeds that budget value on all nine configurations; on the seven magnitude configurations with a positive $R$ the two agree within about a factor of two, and at 70\% on DistilBERT and BERT $R$ is negative against a budget value near 1.7. Summed over configurations, losing the stranded budget plausibly accounts for much of the magnitude harm, while most of the Wanda harm remains after it, consistent with seven of the nine positive $U$ harms being Wanda; part of that Wanda remainder may be the placebo's residual score gap (Appendix~\ref{app:registration}, deviation (vii)). $S$ is not a clean budget effect either: it also carries the usable arm's row rewrite, and before recovery $U$ is $-1.5$ to $-1.9$ on four magnitude configurations. Nor is the budget the whole story: the near arm, whose upstream rows are each read by one weight, scores about like the isolate arm, so a row read by one weight costs about as much as a row read by none. The calibration is rough: it uses slopes over 10 sparsity points and treats a loss concentrated in the value and feed-forward input matrices as a uniform change in density.

\begin{table*}[t]
\centering
\footnotesize
\setlength{\tabcolsep}{3pt}
\caption{What each follow-up contrast changes between its two arms ($\checkmark$: differs; --: same). Unread rows: upstream rows that no kept weight reads; one-read rows: rows read by a single kept weight; row rewrite: whole upstream rows emptied and their count refilled matrix-wide.}
\label{tab:ident}
\begin{tabular}{lcccccc}
\toprule
Contrast & Emptied & Concen- & Unread & One-read & Row & Own \\
 & columns & tration & rows & rows & rewrite & placebo \\
\midrule
$R$ = placebo $-$ isolate & $\checkmark$ & $\checkmark$ & $\checkmark$ & -- & -- & yes \\
$U$ = placebo $-$ usable & $\checkmark$ & $\checkmark$ & -- & -- & $\checkmark$ & no \\
$N$ = near placebo $-$ near & -- & $\checkmark$ & -- & $\checkmark$ & -- & yes \\
$S$ = usable $-$ isolate & -- & -- & $\checkmark$ & -- & $\checkmark$ & no \\
$E$ = near $-$ usable & $\checkmark$ & -- & -- & $\checkmark$ & $\checkmark$ & no \\
\bottomrule
\end{tabular}
\end{table*}

\begin{table*}[t]
\centering
\footnotesize
\setlength{\tabcolsep}{3.5pt}
\caption{Registered follow-up at the 5\% dose. Entries are mean paired differences in MNLI points, first arm minus second: $U$ placebo minus usable; $N$ near placebo minus near; $S$ usable minus isolate; $R$ placebo minus isolate, equal to the dial harm on every row. Positive $U$, $N$ or $R$: the emptying or concentrating arm scored lower. Positive $S$: the usable arm scored higher. $S = R - U$ exactly; $E$ (near minus usable) and every interval are in Table~\ref{tab:r1ci}. A star marks a mean above 1 whose 95\% paired interval excludes zero; the intervals that decide the labels are quoted in the text.}
\label{tab:r1}
\begin{tabular}{llrrrr@{\hspace{10pt}}rrrr}
\toprule
 & & \multicolumn{4}{c}{\emph{Magnitude}} & \multicolumn{4}{c}{\emph{Wanda}} \\
Model & $s$ (\%) & $U$ & $N$ & $S$ & $R$ & $U$ & $N$ & $S$ & $R$ \\
\midrule
DistilBERT & 50 & $+0.85$ & $+1.26^{*}$ & $+0.53$ & $+1.38^{*}$ & $+0.89$ & $+1.03^{*}$ & $+0.22$ & $+1.11^{*}$ \\
DistilBERT & 60 & $+0.91$ & $+2.13^{*}$ & $+1.42^{*}$ & $+2.33^{*}$ & $+0.98$ & $+1.19^{*}$ & $+0.38$ & $+1.36^{*}$ \\
DistilBERT & 70 & $-1.21$ & $-0.24$ & $+0.71$ & $-0.51$ & $+0.63$ & $+1.31^{*}$ & $+0.73$ & $+1.36^{*}$ \\
BERT & 50 & $+0.29$ & $+0.49$ & $+0.25$ & $+0.54$ & $+0.36$ & $+0.45$ & $+0.15$ & $+0.50$ \\
BERT & 60 & $-0.55$ & $+0.68$ & $+1.39^{*}$ & $+0.84$ & $+0.28$ & $+0.42$ & $+0.23$ & $+0.51$ \\
BERT & 70 & $-2.59$ & $-0.64$ & $+2.02^{*}$ & $-0.57$ & $+0.24$ & $+1.01^{*}$ & $+0.73$ & $+0.97$ \\
RoBERTa & 50 & $-0.11$ & $+1.05^{*}$ & $+1.37^{*}$ & $+1.26^{*}$ & $+0.53$ & $+0.78$ & $+0.28$ & $+0.80$ \\
RoBERTa & 60 & $+0.02$ & $+2.78^{*}$ & $+2.94^{*}$ & $+2.96^{*}$ & $+0.36$ & $+0.79$ & $+0.38$ & $+0.74$ \\
RoBERTa & 70 & $+0.34$ & $-0.11$ & $+0.61$ & $+0.95$ & $+0.89$ & $+1.18^{*}$ & $+0.26$ & $+1.15^{*}$ \\
\bottomrule
\end{tabular}
\end{table*}

\paragraph{What the dial contrast bundles.}
The dial's registered contrast bundles emptying, concentrated removal and the stranding of upstream rows, and on two of six matrix types it is a structured removal of value dimensions and hidden neurons; the flip is the harm of that bundle. What the follow-up supports is narrow and exploratory, formed after both runs: part of the harm tracks the stranded budget, more on magnitude than on Wanda, and a row read by one weight costs about as much, in point estimates, as a row read by none, which argues against zero-reader stranding being the whole story. If the usable arm and the placebo tied, three or more intervals wholly below zero among 18 would occur with probability about 0.01 under independent normal errors, and more often under the positive correlation that shared seeds induce, so the three observed suggest, but do not show, that the row rewrite helps by itself. The arms that would separate the mechanisms are listed in Section~\ref{sec:limitations}.

\subsection{Second follow-up: a residual-only dial (exploratory)}
\label{sec:dial-r2}

\paragraph{Why, and when it was registered.}
Section~\ref{sec:limitations} names, as one arm that would help separate the mechanisms, isolate and near arms restricted to the query, key, value and feed-forward input matrices, where an emptied column is still carried by the residual stream and nothing is stranded. We registered that design on 2026-11-24 (Appendix~\ref{app:registration}), after the dial and the first follow-up had run and after the readings above were written, so it is an exploratory, registered test of a post-hoc question, not a confirmation of the dial. The dial's flip and the first follow-up's labels stand as registered whatever it shows. Before registration, to check the pipeline on real weights, one configuration was run on CPU (DistilBERT, magnitude, 50\%, seed 5, isolate and near arms), and its two accuracies were seen (77.63 and 77.62); those runs are not part of the study. The 0.5-point margin and the sample size were set from the first follow-up's near minus isolate contrast, which was already between $-0.15$ and $+0.50$ points on every configuration, so a small primary contrast was the expected outcome.

\paragraph{Design.}
This follow-up uses the dial's 18 configurations and seeds, at the 5\% dose only. Four arms apply the dial's isolate and placebo and the first follow-up's near and near-placebo arms only to the query, key, value and feed-forward input matrices, with the same chosen columns, and keep the repaired mask on the attention-output and feed-forward-output matrices. Every matrix keeps the dial's count of weights (on Wanda, each row's count), no arm strands a kept weight (zero in every run), and on the residual-reading matrices each isolate mask equals the first follow-up's isolate mask bit for bit. To keep them apart from the first follow-up's contrasts of the same letters, we write this study's contrasts with a subscript. The primary contrast is $E_{\mathrm{res}}$ = near $-$ isolate (called $E$ in its registration): the two arms remove the same weights except that near leaves each chosen column its highest-scoring kept weight, so $E_{\mathrm{res}}$ is the cost of emptying a column rather than leaving it one weight, with no stranding in either arm. The registered analysis is per model: each seed's mean of $E_{\mathrm{res}}$ over the model's six configurations, with a 95\% $t$-interval over seeds. The sign label is ``emptying harms'' if at least two of the three models have a lower bound above zero, ``emptying helps'' if at least two have an upper bound below zero, and ``no consistent sign'' otherwise; the size label, at a margin of 0.5 points, is ``below 0.5'' if every model's interval lies inside $(-0.5, +0.5)$, ``0.5 or more'' if any lower bound exceeds 0.5, and ``size not resolved'' otherwise. The placebo contrast $R_{\mathrm{res}}$ (placebo $-$ isolate) and $N_{\mathrm{res}}$ (near placebo $-$ near) are secondary: the registration asks for their per-model and per-configuration intervals, with Holm over the 18 configurations and a 1-point margin, reported without labels. With one positive control per configuration and one dense run per model, 1{,}077 runs, all with status ok; every positive control collapsed, each model's dense accuracy and all its predictions equal the dial's exactly, and every seed's training subset equals the dial's.

\paragraph{Result.}
The registered verdict is $E$: ``no consistent sign, below 0.5'' (Table~\ref{tab:r2pool}); ``no consistent sign'' is the rule's residual case, not a claim that the estimates differ in sign. Averaged over each model's six configurations, every model's interval lies inside $\pm0.5$ points: DistilBERT $+0.086$ $[-0.006,+0.178]$, BERT $+0.104$ $[-0.031,+0.238]$, RoBERTa $+0.168$ $[-0.077,+0.413]$. All three point estimates are positive (and 17 of the 18 per-configuration means), but none of the three intervals excludes zero, and no per-configuration $E_{\mathrm{res}}$ passes Holm (Table~\ref{tab:r2pairs}). Every model's upper bound is at most $+0.413$ points, so for each model's configuration average the intervals exclude a cost above about 0.41 points for emptying the chosen residual-read columns rather than leaving each one weight. This is narrower than ``emptying is harmless'': $E_{\mathrm{res}}$ compares emptying with keeping a single, top-scoring weight, not with an unconcentrated removal, so it also carries that weight's value, and single configurations are less precise (RoBERTa magnitude at 60\%: $+0.92$ $[-0.22,+2.07]$).

\paragraph{Secondary contrasts (no registered labels).}
$R_{\mathrm{res}}$ is above zero in point estimate for every model: $+0.527$ $[+0.002,+1.052]$ for DistilBERT, $+0.326$ $[-0.002,+0.653]$ for BERT and $+0.801$ $[+0.035,+1.568]$ for RoBERTa. So part of the dial harm may remain when nothing is stranded. We do not claim more. The contrast has no registered label, BERT's interval touches zero, no single configuration passes Holm (smallest adjusted $p$ 0.10), no lower bound comes near the 1-point margin, and we chose the design after seeing the dial. $R_{\mathrm{res}}$ is also smaller than the dial harm over the same seeds ($+1.17$, $+0.46$ and $+1.31$). Part of that gap is expected, since this study doses four of the six matrix types and those held 0.57 to 0.59 of the dial's removed weights. Scaling the dial harm by that share gives about $+0.68$, $+0.27$ and $+0.76$ (Appendix~\ref{app:r2}, post hoc), close to what we see. $N_{\mathrm{res}}$ runs from $+0.252$ to $+0.465$, and all three intervals reach zero; one configuration passes Holm (RoBERTa Wanda at 60\%, $+0.47$ $[+0.25,+0.69]$, Holm $p = 0.0065$). With $E_{\mathrm{res}}$ small and $N_{\mathrm{res}}$ at 0.54 to 0.88 of $R_{\mathrm{res}}$, the pattern fits a concentration account, but it does not identify one: $R_{\mathrm{res}}$ mixes emptying with concentration, and $N_{\mathrm{res}}$ is not separated from zero.

\paragraph{Against the first follow-up (post hoc).}
Averaged over the 18 configurations, $R_{\mathrm{res}}$ is $+0.55$ points, against $+0.17$ for the first follow-up's $U$, although the usable arm also empties these residual-read columns, as well as the output-side columns and the stranded rows, and refills that budget elsewhere. The two contrasts use different placebos and different dosed matrices, so this is not a test; it fits the conjecture in Section~\ref{sec:limitations} that the usable arm's row rewrite helps by itself, and it means that the fall from 0.98 under $R$ to 0.17 under $U$ in the first follow-up should not be read as the share of the dial harm that stranding explains.
 \section{Limitations}
\label{sec:limitations}

\paragraph{Scope.}
We study three encoders, one checkpoint each, one task (MNLI) and one recovery budget (1{,}000 training examples, 3 epochs, masks
fixed). We measure accuracy and perplexity only, not latency or memory; whether unstructured sparsity saves either depends on
hardware and kernels~\citep{hoefler2021sparsity}. A seed varies the chosen columns, the training subset, the data order and dropout, not the checkpoint, and the registered intervals do not include dev-set sampling noise (a post-hoc bootstrap that adds it is in Appendix~\ref{app:posthoc}). With more recovery data the gaps may close; post hoc, the contrast before recovery falls on partly different configurations, including BERT with Wanda, whose harm recovery shrinks below the margin (Appendix~\ref{app:contrasts}), so the verdict depends on the recovery budget. Fine-tuning BERT-family encoders on small data is unstable across seeds~\citep{mosbach2021stability,dodge2020finetuning}, which may contribute to the right-skewed per-seed harms. The 1{,}000-example budget was fixed before this study, for cost; it lies between one-shot pruning, Wanda's native setting, and the full-data
fine-pruning usual for encoders~\citep{sanh2020movement,kurtic2022obert}. For one-shot use the pre-recovery contrast
(Table~\ref{tab:prerec}) is the closer estimand; on six configurations, five of them magnitude, the mean harm is larger after recovery than before. Recovery uses no distillation, and after it the magnitude arms at 70\% stay far below dense (RoBERTa near the majority class; Appendix~\ref{app:absolute}), so the 1-point margin is read against accuracies well below the checkpoints' own. Larger language models were
dropped before the test because the registered sample sizes were unaffordable (Section~\ref{sec:dial}). The chosen
columns are drawn at random rather than by score, because on Wanda the lowest-scoring columns may hold nothing but repair-restored weights, which no placebo
can score-match; a pruner that empties its lowest-scoring columns, as real pruners do, was not tested (the registration listed it as a sensitivity variant), and rows were
never emptied as a chosen factor (the usable arm empties only rows that are already unread). The 5\% dose far exceeds what these pruners empty (Section~\ref{sec:dial}), and magnitude masks empty only value-projection
columns, which strand nothing (Appendix~\ref{app:posthoc}); the result describes the imposed dose, not a typical mask.

\paragraph{Statistics.}
The rule filters on the mean and tests against zero, has no multiplicity correction (Holm keeps 5 of the 8 qualifiers)
and a dose term that compares only the 0.5\% and 5\% doses; read as a rise at every dose, it would drop RoBERTa
magnitude at 60\% and Wanda at 70\% and leave the flip at 50\% only. The 18 configurations share seeds, training subsets
and column groups, so their harms are correlated and counts such as 16 of 18 are not independent. The 1-point margin is a
convention. The follow-up's equivalence rules are one-sided, and its Holm correction is applied within each contrast,
not across contrasts or the three studies. The second follow-up's size label is two-sided.

\paragraph{What the follow-ups do not separate.} The usable arm has no score-matched placebo of its own, removes whole upstream rows and spends their budget elsewhere,
and drops Wanda's per-row counts in those matrices; we conjecture that this row rewrite, not usable count, is why it
beats the placebo on three magnitude configurations, and if so it also inflates the drop from $R$ to $U$. Showing
equivalence within 1 point for Wanda harms this close to the margin would need tens to thousands of seeds per
configuration. In the first follow-up the near arm still leaves an output-side upstream row read by a single weight, so it
does not separate concentration from near-stranding, and no arm of that study cuts only some matrix types. Three arms would help separate emptying,
concentration and stranding: a usable arm with its own placebo, a near arm that also restores the single-read upstream
rows, and isolate and near arms restricted to the query, key, value and feed-forward input matrices, where nothing is
stranded, each with its own placebo. The third was run as a second follow-up (Section~\ref{sec:dial-r2}); the first two were not. That follow-up's $E_{\mathrm{res}}$ compares
emptying with keeping one top-scoring weight, not with an unconcentrated removal, and its $R_{\mathrm{res}}$ still bundles emptying with
concentration, so it bounds the cost of emptying over keeping one weight; it does not separate emptying from concentration, which would need an unconcentrated comparison arm without stranding.

\paragraph{Controls and registration.}
On Wanda the placebo's score match is rough in layers whose chosen columns carry outlier activations, in the direction that favors harm; a secondary regression of $R$ on the score gap (not an estimate of $U$, and on BERT and RoBERTa Wanda an extrapolation beyond the observed gaps) moves
six Wanda harms to intervals including zero (RoBERTa at 50, 60 and 70\%, the first two to $+0.19$ and $+0.07$; DistilBERT at 70\%; BERT at 60 and 70\%), while DistilBERT Wanda at 50 and 60\% and BERT Wanda at 50\% still exclude zero (Table~\ref{tab:r1extra}). The positive control cannot fail on these encoders, so neither it
nor the score match shows that the test can detect a harm from body pruning. Random columns sometimes hit the outlier
dimensions of BERT-family encoders~\citep{kovaleva2021bertbusters}; post hoc, no qualifying configuration shows a detectable association between hits and harm (Appendix~\ref{app:posthoc}).
 \section{Conclusion}
\label{sec:conclusion}

We asked whether emptying input columns of a pruned matrix costs accuracy when the number of kept weights is held fixed
and an approximately score-matched placebo removes the same number elsewhere. Under a pre-specified rule, after a short,
unconverged recovery, the answer was yes for the registered arm on 8 of 18 model--selector--sparsity configurations, all
DistilBERT or RoBERTa, in the sense that the mean harm exceeded 1 MNLI point with an interval above zero; no lower bound
exceeded 1, and BERT's harms were smaller (five of its six means positive, none above 1). The dose was 7 to about 1{,}400 times what these pruners empty
themselves, so the result describes an imposed stress test, not a typical mask.

The exploratory follow-up showed that the registered arm is a bundle. On two of six matrix types, emptying a column
removes a value dimension or hidden neuron and strands the upstream row that writes it, about 2\% of the kept weights.
Reallocating that budget cut the mean harm from 0.98 to 0.17 points over all 18 configurations, in an arm without its
own placebo; the gain is about what the sparsity curve assigns to that budget, which covers much of the magnitude harm
but leaves most of the Wanda harm. Keeping one weight per chosen column changed little. So stranded budget is part of
the story, not all of it. A second exploratory follow-up, registered after the dial and the first follow-up had run,
applied the arms only to the query, key, value and feed-forward input matrices, where nothing is stranded
(Section~\ref{sec:dial-r2}). There, averaged over each model's six configurations, emptying a column rather than
leaving it one weight changed accuracy by less than 0.5 points in every model (95\% intervals), with no consistent
sign. The placebo contrast kept a positive point estimate in all three models, with intervals above zero in two, so
some harm plausibly remains without stranding; that contrast carries no registered label and does not separate
emptying from concentration. It also averages more than three times the first follow-up's 0.17 points, which
suggests that part of the usable arm's gain came from its row rewrite rather than from usable count.

The practical point is about controls that impose structured removals. A comparison at matched kept count can hide
unequal usable counts when the removal empties one side of a coupled pair. The pruners' own masks on these encoders
strand few weights (Appendix~\ref{app:posthoc}), so here the control's construction, not the pruners, created the
problem; we did not measure stranding in large language models. We suggest that studies attributing a gap to emptied
units, or to connectivity in general, report the kept weights in units that nothing reads, as effective sparsity
does~\citep{vysogorets2023connectivity}, and in units that only one weight reads, and check which matrix types a mask
touches, before drawing the conclusion.
\conclusionextra
  
\bibliographystyle{plainnat}

\appendix
\section{Absolute Accuracies and a Multiplicity Check}
\label{app:absolute}

Table~\ref{tab:absolute} gives the fine-tuned MNLI matched-dev accuracy behind every harm in Section~\ref{sec:dial}.
Dense accuracies are 82.21 (DistilBERT), 84.69 (BERT) and 87.28 (RoBERTa); the majority class is 35.45\%, and a
positive control that zeroes the classifier scores 31.82. The repaired mask (dose 0) is the arms' common starting
point. Moving 5\% of each matrix's input-column budget costs accuracy in both arms, about 1 to 7 points for the placebo; the repair-to-placebo comparison changes several mask properties at once, so we do not attribute this loss to one of them. The last column adjusts the $p$-value of each configuration's paired
$t$-test against zero by Holm's method over the 18 configurations. The registration disclosed the multiplicity and chose not to correct for it; under Holm the
qualifiers DistilBERT magnitude at 60\% and Wanda at 70\% and RoBERTa magnitude at 60\% have adjusted $p$ above 0.05, and two
models qualify together only at 50\% sparsity. RoBERTa with magnitude at 70\% sits near the majority class in every
arm, so its harm, with an interval compatible both with no loss and with a loss above 1 point, says little about isolation.

\begin{table*}[t]
\centering
\footnotesize
\setlength{\tabcolsep}{4pt}
\caption{Mean fine-tuned MNLI accuracy (points) at the 5\% dose. Repaired: dose 0. Usable: the follow-up's usable arm
(Section~\ref{sec:dial-r1}). Harm: placebo minus isolate. $^{*}$: qualifies under the registered rule.
0.5\%: mean harm at the 0.5\% dose, the other end of the registered dose term. Holm: adjusted $p$ for harm $\neq 0$ over the 18 configurations (not registered). $^{\dagger}$: every arm within 4 points of
the majority class.}
\label{tab:absolute}
\begin{tabular}{lrrrrrrrrr}
\toprule
Model & $s$ (\%) & $n$ & Repaired & Placebo & Isolate & Usable & Harm & 0.5\% & Holm $p$ \\
\midrule
\multicolumn{10}{l}{\emph{Magnitude}} \\
DistilBERT & 50 & 10 & 79.16 & 77.72 & 76.34 & 76.87 & $+1.38$$^{*}$ & $+0.04$ & 0.035 \\
DistilBERT & 60 & 10 & 72.66 & 70.47 & 68.13 & 69.55 & $+2.33$$^{*}$ & $+0.14$ & 0.069 \\
DistilBERT & 70 & 10 & 45.30 & 44.33 & 44.84 & 45.54 & $-0.51$ & $-0.27$ & 0.787 \\
BERT & 50 & 17 & 82.06 & 81.11 & 80.57 & 80.82 & $+0.54$ & $+0.06$ & 0.014 \\
BERT & 60 & 17 & 77.65 & 75.32 & 74.49 & 75.88 & $+0.84$ & $+0.05$ & 0.069 \\
BERT & 70 & 17 & 51.36 & 47.39 & 47.96 & 49.98 & $-0.57$ & $-0.49$ & 0.787 \\
RoBERTa & 50 & 17 & 82.06 & 78.90 & 77.64 & 79.01 & $+1.26$$^{*}$ & $-0.10$ & 0.022 \\
RoBERTa & 60 & 17 & 68.94 & 61.87 & 58.91 & 61.85 & $+2.96$$^{*}$ & $-0.31$ & 0.065 \\
RoBERTa$^{\dagger}$ & 70 & 17 & 38.59 & 37.03 & 36.08 & 36.69 & $+0.95$ & $-0.22$ & 0.787 \\
\midrule
\multicolumn{10}{l}{\emph{Wanda}} \\
DistilBERT & 50 & 10 & 80.70 & 79.47 & 78.36 & 78.58 & $+1.11$$^{*}$ & $+0.08$ & 0.014 \\
DistilBERT & 60 & 10 & 78.83 & 77.04 & 75.68 & 76.06 & $+1.36$$^{*}$ & $+0.14$ & 0.001 \\
DistilBERT & 70 & 10 & 72.01 & 68.85 & 67.49 & 68.22 & $+1.36$$^{*}$ & $+0.14$ & 0.065 \\
BERT & 50 & 17 & 82.61 & 81.75 & 81.25 & 81.40 & $+0.50$ & $+0.08$ & 0.001 \\
BERT & 60 & 17 & 81.12 & 79.89 & 79.39 & 79.61 & $+0.51$ & $+0.06$ & 0.016 \\
BERT & 70 & 17 & 76.51 & 73.70 & 72.72 & 73.46 & $+0.97$ & $+0.11$ & 0.008 \\
RoBERTa & 50 & 17 & 85.02 & 82.90 & 82.10 & 82.37 & $+0.80$ & $+0.01$ & 0.001 \\
RoBERTa & 60 & 17 & 82.33 & 79.78 & 79.04 & 79.42 & $+0.74$ & $+0.04$ & 0.001 \\
RoBERTa & 70 & 17 & 75.25 & 71.22 & 70.07 & 70.33 & $+1.15$$^{*}$ & $+0.00$ & 0.007 \\
\bottomrule
\end{tabular}
\end{table*}
 \section{Post-hoc Checks on Stored Data}
\label{app:posthoc}

Everything here was computed after the dial and the first follow-up, on CPU, from the stored masks, accuracies and predictions. None of it
is registered, and none of it changes a label.

\paragraph{The registered result: operating characteristic, seeds and epochs.}
Post hoc, a simulation at the realized seed counts and paired spreads returns \emph{flip} with probability
0.002, 0.07, 0.56 and 0.99 at a common true harm of 0, 0.5, 0.8 and 1.0 points (normal errors, independent configurations, dose condition ignored, which can only raise them; \texttt{pass4\_checks.py}; \texttt{seed\_epoch\_checks.py}, with another random seed, gives 0.08 and 0.57 at 0.5 and 0.8). The configurations share seeds and, within a model, are positively correlated; with the observed correlation the values are 0.003, 0.09, 0.40 and 0.84 (multivariate normal), and a joint bootstrap of per-seed residuals, recentred so that every configuration's true harm is the stated value, gives 0.004, 0.09, 0.39 and 0.83 (200{,}000 simulations). The bootstrap resamples whole seed rows; its first ten slots draw only from the ten seeds that every configuration has, and the residuals are recentred within each pool of draws. The 18 harms also differ
from one another (Cochran's $Q = 56.6$ on 17 degrees of freedom, $I^2 = 70\%$, approximate because the configurations share seeds), so no single value describes them. Seeds 7, 9 and 11 give the three largest harms on all five DistilBERT qualifiers (a seed effect shared by DistilBERT's configurations rather than a tail of any one), the median per-seed harm is below 1 point on 4 of the 8 qualifiers (the registered criterion is the mean), and dropping any one seed moves the number of qualifiers between 7 and 9 while the verdict stays \emph{flip}. A seed fixes the column group, the training subset and the data order together, so a seed-by-configuration split of the variance (seed 49\% and configuration 28\% for DistilBERT, 27\% and 16\% for BERT, 27\% and 10\% for RoBERTa; without replication the interaction sits in the residual) cannot isolate the column group. The mean correlation of per-seed harm over cross-model configuration pairs (shared seeds) is $+0.38$ between DistilBERT and BERT, $+0.17$ between DistilBERT and RoBERTa, the two models that make the flip, and $-0.02$ between BERT and RoBERTa ($+0.71$, $+0.17$ and $-0.03$ for each model's harm averaged over its configurations). The harm is taken after the registered 3 epochs, before recovery has converged: on the qualifiers the placebo still gains 0.21 to 5.68 points in the third epoch (more than 1 point on 5 of 8), and the harm falls in that epoch on 5 of 8 (Table~\ref{tab:epochs}).

\paragraph{What the pruners empty themselves.}
Table~\ref{tab:posthoc} rebuilds each unrepaired (base) mask on CPU from the pinned checkpoints. The rebuilt masks match the stored counts of emptied rows and columns on every matrix, which is what the table uses, and the stored per-layer hash on most matrices; for the magnitude mismatches we checked, the other tie order at the top-$k$ cutoff reproduces the stored hash, and the remaining Wanda mismatches are consistent with floating-point near-ties in the score order (31 to 35 of 36, or 65 to 72 of 72, matrices match per configuration). Magnitude empties 2 to 12 input columns per model and
sparsity, all in the value projection, whose input is the
residual stream, so it strands nothing (RoBERTa's magnitude masks also empty one or two output rows of the attention
output projection). Wanda empties 6 to 594, mostly in the feed-forward output, and strands up to
1.51\% of the feed-forward input weights. The 5\% dose empties 2{,}064 columns per run in DistilBERT and 4{,}128 in BERT
and RoBERTa, 7 to about 1{,}400 times as many. Repairing those few emptied lines changes accuracy by $0.08$ points or
less on 17 of 18 configurations, and no interval excludes zero; the repair returns one weight per line, so this is the same
single-weight reading as the near arm and does not show that stranding is harmless. It restores one weight in each of at most 594 lines, against 2{,}064 or 4{,}128 columns in the dial, so it tests a far smaller change than the dial.

\paragraph{Intervals and dose.}
Post hoc, the same 8 configurations qualify with percentile-bootstrap intervals, or with a Wilcoxon signed-rank test in place of the interval. On stored predictions, a two-level paired bootstrap (resampling seeds and, independently, dev examples, with each example draw shared across the sampled seeds and both arms) keeps every
qualifier's lower bound above zero. It is not a stricter test: for RoBERTa magnitude at 60\% its lower bound is $+1.21$,
against $+0.80$ for the registered $t$-interval, which decides; a
seeds-only percentile bootstrap gives $+1.25$, so the difference comes from percentile intervals at 17 seeds, not from the
added dev-set resampling. Across all four doses (0.5, 1, 2 and 5\%) the rank correlation of per-seed harm with dose, pooled over seeds, is positive on 16 of 18 configurations, including all 8 qualifiers (Spearman $\rho$ from $+0.38$ to $+0.71$ on these, which the dose condition partly selected; the two negative values are the negative-mean magnitude configurations at 70\%; descriptive only, since the four doses of one seed are not independent and single seeds can run the other way); the means rise
monotonically on 6 of the 8 qualifiers, and at the 2\% dose no configuration's mean harm exceeds $+0.89$ points, so the registered effect appears at the 5\% dose.

\paragraph{Single-reader shares in the follow-up masks.}
Post hoc, rebuilding the masks on CPU for seeds 5--7 (the near arm's layer hashes match the stored ones on 65 to 72 of 72 layers, 32 to 36 of 36 for DistilBERT; the misses are near-ties in the score order), the near arm keeps 2.07 to 2.61\% of the kept encoder-body weights in units that only one weight reads, about the 2.07 to 2.11\% the isolate arm leaves unread on the same seeds (2.06 to 2.11\% over all runs), against at most 0.005\% (magnitude) and 0.67\% (Wanda) in the repaired masks both arms start from. This describes the masks only: the share is nearly constant across configurations, so it does not explain why the harm varies.

\paragraph{Outlier dimensions.}
Matching per-weight scores does not equate how much each input dimension matters; hits on outlier dimensions show no detectable association with harm. BERT-like encoders have a few LayerNorm dimensions whose removal is disproportionately harmful~\citep{kovaleva2021bertbusters}.
We marked a dimension as an outlier when its LayerNorm weight or bias has a robust $|z| > 6$ in at least half of the body
LayerNorms, and counted per seed how many chosen columns of the residual-reading matrices hit one. No qualifier shows a detectable association (Spearman $|\rho| \le 0.42$, unadjusted $p \ge 0.096$). Across all 18 configurations the smallest $p$ is for BERT magnitude at 60\%, which did not qualify ($\rho = 0.61$, $p = 0.009$; $0.161$ after Holm over the 18 configurations). A variant list run in the same check, marking a dimension when its $|z| > 6$ in at least one body LayerNorm, gives every qualifier $p \ge 0.41$; its smallest $p$ is $0.007$, for BERT magnitude at 70\%, which did not qualify ($0.130$ after Holm).

\begin{table*}[t]
\centering
\scriptsize
\setlength{\tabcolsep}{2.5pt}
\caption{Post hoc, from stored data. Emptied: input columns that the unrepaired mask empties, summed over the encoder
body (V: value projection; out: attention output projection; FFN-out: feed-forward output). Stranded: share of the value
(V) and feed-forward input (FFN-in) kept weights whose output column is empty, in percent. Repair $-$ base: fine-tuned
accuracy of the repaired mask minus the unrepaired mask, points, 95\% paired $t$. Boot LB: lower bound of the two-level bootstrap interval of the dial harm at the 5\% dose ($B = 4{,}000$; a second bootstrap seed moves the qualifiers' bounds by up to 0.063, all still above zero). $\rho$: Spearman correlation of per-seed harm with dose. Boot LB is shown for the 8 qualifiers only.}
\label{tab:posthoc}
\begin{tabular}{llrlcccc}
\toprule
Model & Selector & $s$ (\%) & Emptied (where) & Stranded (\%) V / FFN-in & Repair $-$ base & Boot LB & $\rho$ \\
\midrule
DistilBERT & magnitude & 50 & 2 (2 V) & 0.00 / 0.00 & $0.00$ $[-0.02,+0.02]$ & $+0.68$ & $+0.61$ \\
DistilBERT & magnitude & 60 & 2 (2 V) & 0.00 / 0.00 & $-0.01$ $[-0.03,+0.02]$ & $+0.90$ & $+0.38$ \\
DistilBERT & magnitude & 70 & 7 (7 V) & 0.00 / 0.00 & $+0.04$ $[-0.03,+0.11]$ & -- & $-0.09$ \\
BERT & magnitude & 50 & 4 (4 V) & 0.00 / 0.00 & $0.00$ $[-0.01,+0.02]$ & -- & $+0.37$ \\
BERT & magnitude & 60 & 5 (5 V) & 0.00 / 0.00 & $-0.02$ $[-0.06,+0.02]$ & -- & $+0.25$ \\
BERT & magnitude & 70 & 6 (6 V) & 0.00 / 0.00 & $+0.06$ $[-0.49,+0.61]$ & -- & $-0.06$ \\
RoBERTa & magnitude & 50 & 3 (3 V) & 0.00 / 0.00 & $-0.01$ $[-0.05,+0.02]$ & $+0.56$ & $+0.47$ \\
RoBERTa & magnitude & 60 & 8 (8 V) & 0.00 / 0.00 & $-0.08$ $[-0.29,+0.13]$ & $+1.21$ & $+0.38$ \\
RoBERTa & magnitude & 70 & 12 (12 V) & 0.00 / 0.00 & $+1.15$ $[-0.43,+2.73]$ & -- & $+0.25$ \\
\midrule
DistilBERT & Wanda & 50 & 6 (4 FFN-out, 2 V) & 0.00 / 0.02 & $0.00$ $[-0.01,+0.00]$ & $+0.60$ & $+0.71$ \\
DistilBERT & Wanda & 60 & 16 (13 FFN-out, 3 V) & 0.00 / 0.07 & $-0.02$ $[-0.04,+0.00]$ & $+0.91$ & $+0.66$ \\
DistilBERT & Wanda & 70 & 48 (45 FFN-out, 3 V) & 0.00 / 0.24 & $+0.01$ $[-0.01,+0.02]$ & $+0.58$ & $+0.48$ \\
BERT & Wanda & 50 & 36 (35 FFN-out, 1 V) & 0.00 / 0.09 & $+0.01$ $[-0.01,+0.02]$ & -- & $+0.38$ \\
BERT & Wanda & 60 & 83 (78 FFN-out, 3 out, 2 V) & 0.03 / 0.21 & $+0.02$ $[-0.00,+0.04]$ & -- & $+0.30$ \\
BERT & Wanda & 70 & 250 (203 FFN-out, 43 out, 4 V) & 0.47 / 0.55 & $+0.04$ $[-0.02,+0.09]$ & -- & $+0.47$ \\
RoBERTa & Wanda & 50 & 129 (129 FFN-out) & 0.00 / 0.35 & $0.00$ $[-0.03,+0.02]$ & -- & $+0.55$ \\
RoBERTa & Wanda & 60 & 271 (267 FFN-out, 4 out) & 0.04 / 0.72 & $-0.02$ $[-0.05,+0.01]$ & -- & $+0.49$ \\
RoBERTa & Wanda & 70 & 594 (555 FFN-out, 39 out) & 0.42 / 1.51 & $+0.01$ $[-0.19,+0.21]$ & $+0.61$ & $+0.44$ \\
\bottomrule
\end{tabular}
\end{table*}

\begin{table*}[t]
\centering
\small
\caption{Post hoc, the 8 registered qualifiers at the 5\% dose: mean harm (placebo $-$ isolate, points) after each of the
3 recovery epochs, and the placebo's mean accuracy gain in the third epoch. Script:
\texttt{seed\_epoch\_checks.py} in the supplement, run on \texttt{data/runs.csv}.}
\label{tab:epochs}
\begin{tabular}{llrrrrr}
\toprule
Model & Selector & $s$ (\%) & Epoch 1 & Epoch 2 & Epoch 3 & Placebo gain, epoch 3 \\
\midrule
DistilBERT & magnitude & 50 & $+1.98$ & $+1.62$ & $+1.38$ & $+0.36$ \\
DistilBERT & magnitude & 60 & $+2.75$ & $+3.16$ & $+2.33$ & $+2.07$ \\
DistilBERT & Wanda & 50 & $+1.23$ & $+0.99$ & $+1.11$ & $+0.21$ \\
DistilBERT & Wanda & 60 & $+1.70$ & $+1.26$ & $+1.36$ & $+0.24$ \\
DistilBERT & Wanda & 70 & $+1.48$ & $+1.69$ & $+1.36$ & $+1.87$ \\
RoBERTa & magnitude & 50 & $+2.04$ & $+0.92$ & $+1.26$ & $+1.56$ \\
RoBERTa & magnitude & 60 & $+2.84$ & $+3.39$ & $+2.96$ & $+5.68$ \\
RoBERTa & Wanda & 70 & $+2.09$ & $+1.74$ & $+1.15$ & $+1.11$ \\
\bottomrule
\end{tabular}
\end{table*}
 \section{Follow-up Contrasts, Score-Gap Regression and Pre-Recovery Harms}
\label{app:contrasts}

Table~\ref{tab:r1ci} gives every follow-up contrast of Section~\ref{sec:dial-r1} with its 95\% paired $t$-interval over seeds and its Holm-adjusted $p$-value within that contrast over the 18 configurations. Table~\ref{tab:r1extra} adds two post-hoc differences and the secondary score-gap regression for all 18 configurations: for each configuration, the per-seed harm $R$ is regressed by ordinary least squares on the placebo's per-seed score-match gap (the count-weighted mean over matrices of the relative gap between the placebo's and the isolate arm's removed scores), and the intercept with its 95\% interval estimates $R$ at a zero gap. Because $U$ shares $R$'s placebo, and so its gap, the same regression is applied, post hoc, to $U$. The gap is largest when the chosen columns hit outlier inputs, which may also be where emptying costs most, so the intercepts may remove part of a real effect as well as the score mismatch. On magnitude the per-seed gaps are at most 1.6\% per layer at the 5\% dose and straddle zero, so the slopes are large and unstable and the intercepts stay close to the unadjusted means; the regression gives no sign that score mismatch drives the magnitude harms, though it cannot rule that out. On Wanda the gaps are larger and, for BERT and RoBERTa, negative on every seed, so their zero-gap intercepts are extrapolations beyond the observed gaps, with intervals widened by that distance; DistilBERT's gaps reach just above zero.

\begin{table*}[t]
\centering
\scriptsize
\setlength{\tabcolsep}{2.5pt}
\caption{Follow-up contrasts at the 5\% dose, points, mean [95\% paired $t$-interval]; Holm-adjusted $p$ within each contrast over the 18 configurations in parentheses. $U$ = placebo $-$ usable, $N$ = near placebo $-$ near, $E$ = near $-$ usable, $S$ = usable $-$ isolate. Positive $U$ and $N$ favor the placebo; positive $S$ favors the usable arm. $n$: seeds. Holm adjusts within one contrast only, not across the four contrasts.}
\label{tab:r1ci}
\resizebox{\textwidth}{!}{\begin{tabular}{llrrllll}
\toprule
Model & Selector & $s$ (\%) & $n$ & $U$ & $N$ & $E$ & $S$ \\
\midrule
DistilBERT & magnitude & 50 & 10 & $+$0.85 [$+$0.02, $+$1.69] (0.369) & $+$1.26 [$+$0.41, $+$2.10] (0.067) & $-$0.39 [$-$0.51, $-$0.27] ($<$0.001) & $+$0.53 [$+$0.46, $+$0.60] ($<$0.001) \\
DistilBERT & magnitude & 60 & 10 & $+$0.91 [$-$0.64, $+$2.47] (1.000) & $+$2.13 [$+$0.38, $+$3.87] (0.134) & $-$1.04 [$-$1.54, $-$0.54] (0.010) & $+$1.42 [$+$1.05, $+$1.79] ($<$0.001) \\
DistilBERT & magnitude & 70 & 10 & $-$1.21 [$-$2.37, $-$0.06] (0.369) & $-$0.24 [$-$1.26, $+$0.78] (1.000) & $-$0.86 [$-$1.28, $-$0.43] (0.011) & $+$0.71 [$+$0.36, $+$1.05] (0.006) \\
DistilBERT & Wanda & 50 & 10 & $+$0.89 [$+$0.34, $+$1.44] (0.068) & $+$1.03 [$+$0.44, $+$1.61] (0.035) & $-$0.10 [$-$0.27, $+$0.07] (0.869) & $+$0.22 [$+$0.10, $+$0.33] (0.006) \\
DistilBERT & Wanda & 60 & 10 & $+$0.98 [$+$0.47, $+$1.49] (0.031) & $+$1.19 [$+$0.69, $+$1.70] (0.007) & $-$0.14 [$-$0.36, $+$0.08] (0.869) & $+$0.38 [$+$0.19, $+$0.57] (0.006) \\
DistilBERT & Wanda & 70 & 10 & $+$0.63 [$-$0.24, $+$1.51] (0.811) & $+$1.31 [$+$0.31, $+$2.31] (0.112) & $-$0.59 [$-$0.85, $-$0.34] (0.005) & $+$0.73 [$+$0.56, $+$0.90] ($<$0.001) \\
BERT & magnitude & 50 & 17 & $+$0.29 [$+$0.05, $+$0.54] (0.278) & $+$0.49 [$+$0.23, $+$0.75] (0.012) & $-$0.20 [$-$0.28, $-$0.12] ($<$0.001) & $+$0.25 [$+$0.16, $+$0.34] ($<$0.001) \\
BERT & magnitude & 60 & 17 & $-$0.55 [$-$1.07, $-$0.04] (0.369) & $+$0.68 [$+$0.10, $+$1.25] (0.134) & $-$1.26 [$-$1.51, $-$1.01] ($<$0.001) & $+$1.39 [$+$1.17, $+$1.61] ($<$0.001) \\
BERT & magnitude & 70 & 17 & $-$2.59 [$-$4.05, $-$1.13] (0.031) & $-$0.64 [$-$2.17, $+$0.89] (1.000) & $-$1.60 [$-$2.30, $-$0.91] (0.002) & $+$2.02 [$+$1.23, $+$2.81] ($<$0.001) \\
BERT & Wanda & 50 & 17 & $+$0.36 [$+$0.15, $+$0.57] (0.035) & $+$0.45 [$+$0.24, $+$0.66] (0.005) & $-$0.06 [$-$0.15, $+$0.04] (0.869) & $+$0.15 [$+$0.08, $+$0.22] (0.003) \\
BERT & Wanda & 60 & 17 & $+$0.28 [$+$0.01, $+$0.54] (0.369) & $+$0.42 [$+$0.16, $+$0.68] (0.035) & $-$0.11 [$-$0.20, $-$0.01] (0.248) & $+$0.23 [$+$0.13, $+$0.32] ($<$0.001) \\
BERT & Wanda & 70 & 17 & $+$0.24 [$-$0.15, $+$0.63] (1.000) & $+$1.01 [$+$0.48, $+$1.53] (0.012) & $-$0.63 [$-$0.80, $-$0.45] ($<$0.001) & $+$0.73 [$+$0.54, $+$0.93] ($<$0.001) \\
RoBERTa & magnitude & 50 & 17 & $-$0.11 [$-$0.73, $+$0.51] (1.000) & $+$1.05 [$+$0.33, $+$1.76] (0.061) & $-$1.07 [$-$1.33, $-$0.80] ($<$0.001) & $+$1.37 [$+$1.10, $+$1.63] ($<$0.001) \\
RoBERTa & magnitude & 60 & 17 & $+$0.02 [$-$2.63, $+$2.66] (1.000) & $+$2.78 [$+$0.04, $+$5.53] (0.190) & $-$2.74 [$-$3.44, $-$2.04] ($<$0.001) & $+$2.94 [$+$1.97, $+$3.92] ($<$0.001) \\
RoBERTa & magnitude & 70 & 17 & $+$0.34 [$-$1.31, $+$1.99] (1.000) & $-$0.11 [$-$2.24, $+$2.02] (1.000) & $-$0.11 [$-$2.12, $+$1.90] (1.000) & $+$0.61 [$-$0.51, $+$1.74] (0.267) \\
RoBERTa & Wanda & 50 & 17 & $+$0.53 [$+$0.23, $+$0.83] (0.031) & $+$0.78 [$+$0.48, $+$1.09] (0.001) & $-$0.12 [$-$0.24, $-$0.01] (0.248) & $+$0.28 [$+$0.18, $+$0.37] ($<$0.001) \\
RoBERTa & Wanda & 60 & 17 & $+$0.36 [$+$0.05, $+$0.67] (0.278) & $+$0.79 [$+$0.54, $+$1.04] ($<$0.001) & $-$0.36 [$-$0.49, $-$0.23] ($<$0.001) & $+$0.38 [$+$0.28, $+$0.47] ($<$0.001) \\
RoBERTa & Wanda & 70 & 17 & $+$0.89 [$+$0.35, $+$1.43] (0.042) & $+$1.18 [$+$0.64, $+$1.72] (0.005) & $-$0.09 [$-$0.43, $+$0.26] (1.000) & $+$0.26 [$-$0.04, $+$0.56] (0.174) \\
\bottomrule
\end{tabular}}
\end{table*}

\begin{table*}[t]
\centering
\scriptsize
\setlength{\tabcolsep}{3pt}
\caption{Post hoc, follow-up runs at the 5\% dose, points, mean [95\% paired $t$-interval over seeds]. Near $-$ isolate: accuracy of the near arm minus the isolate arm. $N - R$: the near arm's placebo contrast minus the original contrast $R$. Zero-gap $R$: intercept of the secondary per-configuration regression of $R$ on the placebo's score-match gap (an extrapolation on BERT and RoBERTa Wanda; see text), with its slope (points per unit relative gap). Zero-gap $U$: the same regression for $U$, post hoc.}
\label{tab:r1extra}
\resizebox{\textwidth}{!}{\begin{tabular}{llrlllll}
\toprule
Model & Selector & $s$ (\%) & Near $-$ isolate & $N - R$ & Zero-gap $R$ & Slope & Zero-gap $U$ \\
\midrule
DistilBERT & magnitude & 50 & $+$0.14 [$+$0.05, $+$0.22] & $-$0.13 [$-$0.26, $+$0.01] & $+$1.25 [$+$0.41, $+$2.09] & $-$9,786 & $+$0.72 [$-$0.12, $+$1.56] \\
DistilBERT & magnitude & 60 & $+$0.38 [$+$0.06, $+$0.70] & $-$0.21 [$-$0.55, $+$0.13] & $+$1.98 [$+$0.34, $+$3.61] & $-$23,560 & $+$0.65 [$-$0.90, $+$2.20] \\
DistilBERT & magnitude & 70 & $-$0.15 [$-$0.32, $+$0.02] & $+$0.27 [$+$0.07, $+$0.47] & $-$0.61 [$-$1.77, $+$0.54] & $-$5,829 & $-$1.33 [$-$2.57, $-$0.09] \\
DistilBERT & Wanda & 50 & $+$0.12 [$-$0.02, $+$0.25] & $-$0.08 [$-$0.21, $+$0.05] & $+$0.89 [$+$0.01, $+$1.78] & $-$65 & $+$0.58 [$-$0.30, $+$1.46] \\
DistilBERT & Wanda & 60 & $+$0.24 [$+$0.06, $+$0.41] & $-$0.17 [$-$0.36, $+$0.02] & $+$1.00 [$+$0.34, $+$1.67] & $-$97 & $+$0.63 [$-$0.16, $+$1.43] \\
DistilBERT & Wanda & 70 & $+$0.13 [$-$0.02, $+$0.29] & $-$0.05 [$-$0.31, $+$0.21] & $+$0.88 [$-$0.67, $+$2.42] & $-$114 & $+$0.16 [$-$1.28, $+$1.59] \\
BERT & magnitude & 50 & $+$0.05 [$-$0.01, $+$0.10] & $-$0.05 [$-$0.13, $+$0.03] & $+$0.56 [$+$0.19, $+$0.94] & $+$1,514 & $+$0.27 [$-$0.05, $+$0.58] \\
BERT & magnitude & 60 & $+$0.13 [$-$0.07, $+$0.32] & $-$0.16 [$-$0.40, $+$0.08] & $+$1.09 [$+$0.30, $+$1.88] & $+$15,453 & $-$0.39 [$-$1.04, $+$0.25] \\
BERT & magnitude & 70 & $+$0.42 [$-$0.31, $+$1.14] & $-$0.07 [$-$1.05, $+$0.90] & $-$0.42 [$-$1.89, $+$1.06] & $+$7,798 & $-$2.34 [$-$4.21, $-$0.47] \\
BERT & Wanda & 50 & $+$0.09 [$+$0.02, $+$0.16] & $-$0.05 [$-$0.13, $+$0.02] & $+$0.38 [$+$0.07, $+$0.68] & $-$25 & $+$0.29 [$-$0.03, $+$0.61] \\
BERT & Wanda & 60 & $+$0.12 [$+$0.06, $+$0.19] & $-$0.09 [$-$0.16, $-$0.01] & $+$0.27 [$-$0.13, $+$0.68] & $-$42 & $+$0.11 [$-$0.29, $+$0.50] \\
BERT & Wanda & 70 & $+$0.11 [$-$0.14, $+$0.36] & $+$0.04 [$-$0.40, $+$0.47] & $+$0.33 [$-$0.27, $+$0.93] & $-$101 & $-$0.22 [$-$0.74, $+$0.29] \\
RoBERTa & magnitude & 50 & $+$0.30 [$+$0.17, $+$0.43] & $-$0.21 [$-$0.42, $+$0.01] & $+$1.31 [$+$0.52, $+$2.10] & $+$62,375 & $-$0.09 [$-$0.76, $+$0.58] \\
RoBERTa & magnitude & 60 & $+$0.20 [$-$0.52, $+$0.93] & $-$0.18 [$-$1.38, $+$1.02] & $+$3.24 [$+$0.98, $+$5.49] & $+$291,057 & $+$0.17 [$-$2.66, $+$2.99] \\
RoBERTa & magnitude & 70 & $+$0.50 [$-$0.89, $+$1.89] & $-$1.06 [$-$2.58, $+$0.45] & $+$0.78 [$-$1.05, $+$2.60] & $-$161,978 & $+$0.06 [$-$1.61, $+$1.72] \\
RoBERTa & Wanda & 50 & $+$0.15 [$+$0.04, $+$0.26] & $-$0.02 [$-$0.15, $+$0.11] & $+$0.19 [$-$0.52, $+$0.90] & $-$105 & $-$0.10 [$-$0.79, $+$0.59] \\
RoBERTa & Wanda & 60 & $+$0.02 [$-$0.12, $+$0.16] & $+$0.05 [$-$0.10, $+$0.21] & $+$0.07 [$-$0.63, $+$0.78] & $-$104 & $-$0.32 [$-$1.04, $+$0.39] \\
RoBERTa & Wanda & 70 & $+$0.17 [$-$0.07, $+$0.42] & $+$0.03 [$-$0.27, $+$0.33] & $+$1.08 [$-$0.44, $+$2.60] & $-$10 & $+$0.95 [$-$0.52, $+$2.42] \\
\bottomrule
\end{tabular}}
\end{table*}

\paragraph{Before recovery training.}
Every run also stores its accuracy before the 1{,}000-example recovery training. This comparison was not registered. At the 5\% dose, 8 configurations have a mean harm above 1 point with an unadjusted interval excluding zero before recovery (4 keep a Holm-adjusted $p$ below 0.05 over the 18; Table~\ref{tab:prerec}), and only partly the same configurations as the 8 registered qualifiers (3 in common): BERT with Wanda shows a harm before recovery at all three sparsities (two of them with a Holm-adjusted $p$ below 0.05) that recovery training shrinks below the 1-point margin, though not to zero. This is a different estimand from the registered one, which is the harm that remains after recovery; it is not a second verdict. It does say that the registered contrast depends on the recovery budget (Section~\ref{sec:limitations}).

\begin{table}[t]
\centering
\scriptsize
\setlength{\tabcolsep}{3pt}
\caption{Post hoc, registered dial at the 5\% dose: harm (placebo $-$ isolate, points) before and after the 1{,}000-example recovery training, mean [95\% paired $t$-interval over seeds]; Holm $p$: two-sided paired $t$-test of the before-recovery harm against zero, Holm-adjusted over the 18 configurations. The registered rule uses the after-recovery column with a dose term.}
\label{tab:prerec}
\resizebox{\columnwidth}{!}{\begin{tabular}{llrrlrl}
\toprule
Model & Selector & $s$ (\%) & $n$ & Before recovery & Holm $p$ & After recovery \\
\midrule
DistilBERT & magnitude & 50 & 10 & $+$4.21 [$+$0.63, $+$7.78] & 0.310 & $+$1.38 [$+$0.55, $+$2.21] \\
DistilBERT & magnitude & 60 & 10 & $+$0.26 [$-$1.91, $+$2.43] & 1.000 & $+$2.33 [$+$0.58, $+$4.09] \\
DistilBERT & magnitude & 70 & 10 & $-$0.17 [$-$1.00, $+$0.65] & 1.000 & $-$0.51 [$-$1.58, $+$0.56] \\
DistilBERT & Wanda & 50 & 10 & $+$3.15 [$-$0.01, $+$6.31] & 0.504 & $+$1.11 [$+$0.57, $+$1.64] \\
DistilBERT & Wanda & 60 & 10 & $+$3.61 [$-$0.75, $+$7.97] & 0.842 & $+$1.36 [$+$0.92, $+$1.80] \\
DistilBERT & Wanda & 70 & 10 & $+$0.37 [$-$1.58, $+$2.31] & 1.000 & $+$1.36 [$+$0.43, $+$2.30] \\
BERT & magnitude & 50 & 17 & $+$0.57 [$-$1.48, $+$2.62] & 1.000 & $+$0.54 [$+$0.25, $+$0.83] \\
BERT & magnitude & 60 & 17 & $+$0.12 [$-$1.44, $+$1.68] & 1.000 & $+$0.84 [$+$0.19, $+$1.48] \\
BERT & magnitude & 70 & 17 & $+$0.21 [$-$0.65, $+$1.08] & 1.000 & $-$0.57 [$-$1.72, $+$0.58] \\
BERT & Wanda & 50 & 17 & $+$2.14 [$+$1.12, $+$3.17] & 0.008 & $+$0.50 [$+$0.30, $+$0.71] \\
BERT & Wanda & 60 & 17 & $+$2.68 [$+$1.07, $+$4.29] & 0.044 & $+$0.51 [$+$0.22, $+$0.79] \\
BERT & Wanda & 70 & 17 & $+$1.53 [$+$0.10, $+$2.97] & 0.412 & $+$0.97 [$+$0.49, $+$1.45] \\
RoBERTa & magnitude & 50 & 17 & $+$0.43 [$-$2.57, $+$3.43] & 1.000 & $+$1.26 [$+$0.51, $+$2.00] \\
RoBERTa & magnitude & 60 & 17 & $+$1.58 [$+$0.33, $+$2.83] & 0.216 & $+$2.96 [$+$0.80, $+$5.12] \\
RoBERTa & magnitude & 70 & 17 & $-$0.03 [$-$0.45, $+$0.40] & 1.000 & $+$0.95 [$-$0.79, $+$2.69] \\
RoBERTa & Wanda & 50 & 17 & $+$3.39 [$+$1.47, $+$5.30] & 0.030 & $+$0.80 [$+$0.50, $+$1.11] \\
RoBERTa & Wanda & 60 & 17 & $+$5.17 [$+$2.01, $+$8.32] & 0.047 & $+$0.74 [$+$0.44, $+$1.04] \\
RoBERTa & Wanda & 70 & 17 & $+$3.84 [$+$1.05, $+$6.64] & 0.142 & $+$1.15 [$+$0.59, $+$1.71] \\
\bottomrule
\end{tabular}}
\end{table}

 \paragraph{Holm-adjusted contrasts and the score-gap regression (Tables~\ref{tab:r1ci} and~\ref{tab:r1extra}).}
Among the configurations beyond the margin on $N$, Holm is below 0.05 for DistilBERT Wanda at 50 and 60\% and for BERT and RoBERTa Wanda at 70\%, 0.112 for DistilBERT Wanda at 70\%, and 0.06 to 0.19 for the magnitude configurations at 50 and 60\%. Across all 18 $U$ configurations, five pass within-contrast Holm correction ($p<0.05$): BERT magnitude at 70\%, plus four positive configurations under 1 point (BERT Wanda 50\%, $p=0.035$; DistilBERT Wanda 60\%, $p=0.031$; RoBERTa Wanda 50\%, $p=0.031$; RoBERTa Wanda 70\%, $p=0.042$). A regression of the rerun harm $R$ on the placebo's score-match gap is secondary and does not estimate $U$
(the model is specified at the start of this appendix; Table~\ref{tab:r1extra} gives all 18 intercepts); on magnitude the gaps are at most 1.6\% per layer and the intercepts stay near the means; BERT magnitude at 60\% is the only magnitude row whose zero-gap intercept and mean lie on opposite sides of 1 point, at $+1.09$ $[+0.30,+1.88]$; that intercept is fitted to gaps of at most 1.6\% that straddle zero, so it is not evidence of score mismatch. At a zero gap, DistilBERT Wanda at 70\% is $+0.88$ $[-0.67,+2.42]$ and RoBERTa Wanda at 70\% is $+1.08$ $[-0.44,+2.60]$, both including zero, while DistilBERT Wanda at 50 and 60\% still exclude zero ($+0.894$ $[+0.011,+1.776]$, $+1.005$ $[+0.341,+1.668]$). $U$ shares $R$'s placebo and so its score-match gap; the same regression, applied post hoc to $U$ (Table~\ref{tab:r1extra}), moves all nine small positive $U$ harms to intervals that include zero, which may also remove real effect, since the gap is largest where the chosen columns hit outlier inputs; on BERT and RoBERTa Wanda, where every seed's gap is negative, its zero-gap intercepts are extrapolations beyond the observed gaps.
 \section{Dose Response, Pre-Recovery Follow-up Contrasts and a Budget Calibration}
\label{app:revision}

These checks were added in revision, after the dial and the first follow-up, in response to referees; none was registered, and all use the
stored runs (i.e., no new run). Table~\ref{tab:dose} gives the mean dial harm at every dose, the registered lower bound at
5\%, the median per-seed harm, and the placebo's own loss against the repaired mask with the harm as a share of it. No
lower bound reaches 1 point. Table~\ref{tab:prerec_r1} gives the follow-up contrasts before recovery training (the
pruned masks' MNLI accuracy before the 1{,}000-example fine-tuning): the usable arm already scores above the isolate
arm on all 18 configurations (mean $S$ $+1.01$, intervals above zero on 15). Table~\ref{tab:budget} converts the
repaired mask's accuracy loss per sparsity point into the accuracy that 2.1\% of the kept weights is worth at
each sparsity (the slope from the neighbouring sparsities; a range where there are two) and sets it beside $S$ and the
dial harm $R$. The conversion assumes that a loss concentrated in the value and feed-forward input matrices costs what
a uniform density change costs, which need not hold, so the comparison is a rough order of magnitude.

\begin{table*}[t]
\centering
\footnotesize
\setlength{\tabcolsep}{3.5pt}
\caption{Dial harm by dose (placebo minus isolate, points, fine-tuned). LB: registered 95\% $t$ lower bound at 5\%.
Median: median per-seed harm at 5\%. Loss: repaired minus placebo accuracy at 5\%. Share: mean harm divided by Loss.}
\label{tab:dose}
\begin{tabular}{llrrrrrrrrrr}
\toprule
Model & Selector & $s$ & $n$ & 0.5\% & 1\% & 2\% & 5\% & LB & Median & Loss & Share \\
\midrule
DistilBERT & magnitude & 50 & 10 & $+0.04$ & $+0.23$ & $+0.53$ & $+1.38$ & $+0.55$ & $+1.13$ & 1.44 & $+0.96$ \\
DistilBERT & magnitude & 60 & 10 & $+0.14$ & $+0.50$ & $+0.84$ & $+2.33$ & $+0.58$ & $+2.20$ & 2.19 & $+1.06$ \\
DistilBERT & magnitude & 70 & 10 & $-0.27$ & $-0.44$ & $-0.31$ & $-0.51$ & $-1.58$ & $-0.50$ & 0.97 & $-0.53$ \\
BERT & magnitude & 50 & 17 & $+0.06$ & $+0.21$ & $+0.25$ & $+0.54$ & $+0.25$ & $+0.47$ & 0.96 & $+0.57$ \\
BERT & magnitude & 60 & 17 & $+0.05$ & $-0.11$ & $-0.02$ & $+0.84$ & $+0.19$ & $+0.40$ & 2.32 & $+0.36$ \\
BERT & magnitude & 70 & 17 & $-0.49$ & $+0.21$ & $+0.07$ & $-0.57$ & $-1.72$ & $-0.98$ & 3.98 & $-0.14$ \\
RoBERTa & magnitude & 50 & 17 & $-0.10$ & $+0.03$ & $+0.05$ & $+1.26$ & $+0.51$ & $+0.87$ & 3.16 & $+0.40$ \\
RoBERTa & magnitude & 60 & 17 & $-0.31$ & $+0.46$ & $+0.16$ & $+2.96$ & $+0.80$ & $+1.80$ & 7.08 & $+0.42$ \\
RoBERTa & magnitude & 70 & 17 & $-0.22$ & $-1.83$ & $+0.89$ & $+0.95$ & $-0.79$ & $+1.61$ & 1.56 & $+0.61$ \\
\midrule
DistilBERT & wanda & 50 & 10 & $+0.08$ & $+0.28$ & $+0.50$ & $+1.11$ & $+0.57$ & $+0.84$ & 1.23 & $+0.90$ \\
DistilBERT & wanda & 60 & 10 & $+0.14$ & $+0.28$ & $+0.38$ & $+1.36$ & $+0.92$ & $+1.14$ & 1.79 & $+0.76$ \\
DistilBERT & wanda & 70 & 10 & $+0.14$ & $+0.44$ & $+0.51$ & $+1.36$ & $+0.43$ & $+0.91$ & 3.16 & $+0.43$ \\
BERT & wanda & 50 & 17 & $+0.08$ & $+0.23$ & $+0.18$ & $+0.50$ & $+0.30$ & $+0.47$ & 0.85 & $+0.59$ \\
BERT & wanda & 60 & 17 & $+0.06$ & $+0.04$ & $+0.05$ & $+0.51$ & $+0.22$ & $+0.49$ & 1.23 & $+0.41$ \\
BERT & wanda & 70 & 17 & $+0.11$ & $+0.07$ & $+0.26$ & $+0.97$ & $+0.49$ & $+0.76$ & 2.82 & $+0.34$ \\
RoBERTa & wanda & 50 & 17 & $+0.01$ & $+0.15$ & $+0.23$ & $+0.80$ & $+0.50$ & $+0.79$ & 2.12 & $+0.38$ \\
RoBERTa & wanda & 60 & 17 & $+0.04$ & $+0.06$ & $+0.16$ & $+0.74$ & $+0.44$ & $+0.84$ & 2.55 & $+0.29$ \\
RoBERTa & wanda & 70 & 17 & $+0.00$ & $+0.13$ & $+0.11$ & $+1.15$ & $+0.59$ & $+0.96$ & 4.03 & $+0.29$ \\
\bottomrule
\end{tabular}
\end{table*}

\begin{table*}[t]
\centering
\footnotesize
\setlength{\tabcolsep}{3.5pt}
\caption{Follow-up contrasts before recovery training, mean $[95\%$ paired $t]$, points. $R$ placebo minus isolate, $U$
placebo minus usable, $N$ near placebo minus near, $S$ usable minus isolate. After-recovery values are in
Table~\ref{tab:r1ci}.}
\label{tab:prerec_r1}
\begin{tabular}{llrrrrr}
\toprule
Model & Selector & $s$ & $R$ & $U$ & $N$ & $S$ \\
\midrule
DistilBERT & magnitude & 50 & $+4.21$ $[+0.63,+7.78]$ & $+1.81$ $[-1.59,+5.21]$ & $+4.26$ $[+0.66,+7.86]$ & $+2.40$ $[+1.97,+2.84]$ \\
DistilBERT & magnitude & 60 & $+0.26$ $[-1.91,+2.43]$ & $-1.51$ $[-4.15,+1.13]$ & $+0.70$ $[-1.47,+2.86]$ & $+1.77$ $[+1.14,+2.40]$ \\
DistilBERT & magnitude & 70 & $-0.17$ $[-1.00,+0.65]$ & $-0.23$ $[-1.04,+0.58]$ & $+0.07$ $[-0.62,+0.76]$ & $+0.06$ $[-0.12,+0.25]$ \\
BERT & magnitude & 50 & $+0.57$ $[-1.48,+2.62]$ & $-1.91$ $[-4.00,+0.18]$ & $+0.35$ $[-1.57,+2.27]$ & $+2.48$ $[+1.92,+3.04]$ \\
BERT & magnitude & 60 & $+0.12$ $[-1.44,+1.68]$ & $-1.57$ $[-3.10,-0.04]$ & $-0.10$ $[-1.64,+1.43]$ & $+1.69$ $[+1.20,+2.17]$ \\
BERT & magnitude & 70 & $+0.21$ $[-0.65,+1.08]$ & $-0.59$ $[-1.58,+0.39]$ & $+0.04$ $[-0.69,+0.76]$ & $+0.80$ $[+0.41,+1.20]$ \\
RoBERTa & magnitude & 50 & $+0.43$ $[-2.57,+3.43]$ & $-1.56$ $[-4.47,+1.35]$ & $+0.20$ $[-2.69,+3.09]$ & $+1.99$ $[+1.07,+2.91]$ \\
RoBERTa & magnitude & 60 & $+1.58$ $[+0.33,+2.83]$ & $+1.18$ $[-0.21,+2.58]$ & $+1.96$ $[+0.87,+3.05]$ & $+0.40$ $[-0.07,+0.86]$ \\
RoBERTa & magnitude & 70 & $-0.03$ $[-0.45,+0.40]$ & $-0.24$ $[-0.67,+0.20]$ & $-0.14$ $[-0.59,+0.31]$ & $+0.21$ $[+0.05,+0.38]$ \\
\midrule
DistilBERT & wanda & 50 & $+3.15$ $[-0.01,+6.31]$ & $+2.69$ $[-0.27,+5.66]$ & $+3.00$ $[-0.13,+6.13]$ & $+0.46$ $[+0.22,+0.70]$ \\
DistilBERT & wanda & 60 & $+3.61$ $[-0.75,+7.97]$ & $+2.89$ $[-1.52,+7.31]$ & $+3.33$ $[-0.90,+7.56]$ & $+0.72$ $[+0.48,+0.95]$ \\
DistilBERT & wanda & 70 & $+0.37$ $[-1.58,+2.31]$ & $-0.86$ $[-3.15,+1.43]$ & $+0.38$ $[-1.47,+2.22]$ & $+1.23$ $[+0.81,+1.64]$ \\
BERT & wanda & 50 & $+2.14$ $[+1.12,+3.17]$ & $+1.34$ $[+0.43,+2.24]$ & $+1.99$ $[+1.03,+2.96]$ & $+0.80$ $[+0.63,+0.98]$ \\
BERT & wanda & 60 & $+2.68$ $[+1.07,+4.29]$ & $+1.71$ $[+0.01,+3.40]$ & $+2.63$ $[+1.04,+4.22]$ & $+0.97$ $[+0.67,+1.28]$ \\
BERT & wanda & 70 & $+1.53$ $[+0.10,+2.97]$ & $+1.31$ $[-0.24,+2.87]$ & $+1.49$ $[+0.14,+2.84]$ & $+0.22$ $[-0.06,+0.50]$ \\
RoBERTa & wanda & 50 & $+3.39$ $[+1.47,+5.30]$ & $+2.91$ $[+1.03,+4.78]$ & $+3.16$ $[+1.28,+5.04]$ & $+0.48$ $[+0.37,+0.59]$ \\
RoBERTa & wanda & 60 & $+5.17$ $[+2.01,+8.32]$ & $+4.66$ $[+1.38,+7.94]$ & $+4.71$ $[+1.83,+7.59]$ & $+0.51$ $[+0.24,+0.77]$ \\
RoBERTa & wanda & 70 & $+3.84$ $[+1.05,+6.64]$ & $+2.88$ $[-0.16,+5.91]$ & $+3.78$ $[+1.20,+6.37]$ & $+0.97$ $[+0.55,+1.38]$ \\
\bottomrule
\end{tabular}
\end{table*}

\begin{table*}[t]
\centering
\footnotesize
\setlength{\tabcolsep}{3pt}
\caption{Rough budget calibration. Repaired: fine-tuned accuracy of the repaired mask. Slope: points lost per
sparsity point. Worth: accuracy that 2.1\% of the kept weights is worth at that slope. $S$: usable minus isolate after
recovery. $R$: dial harm.}
\label{tab:budget}
\begin{tabular}{llrrrrrr}
\toprule
Model & Sel. & $s$ & Repaired & Slope & Worth & $S$ & $R$ \\
\midrule
DistilBERT & magnitude & 50 & 79.16 & 0.65 & 0.68 & $+0.53$ & $+1.38$ \\
DistilBERT & magnitude & 60 & 72.66 & 0.65--2.74 & 0.55--2.30 & $+1.42$ & $+2.33$ \\
DistilBERT & magnitude & 70 & 45.30 & 2.74 & 1.72 & $+0.71$ & $-0.51$ \\
BERT & magnitude & 50 & 82.06 & 0.44 & 0.46 & $+0.25$ & $+0.54$ \\
BERT & magnitude & 60 & 77.65 & 0.44--2.63 & 0.37--2.21 & $+1.39$ & $+0.84$ \\
BERT & magnitude & 70 & 51.36 & 2.63 & 1.66 & $+2.02$ & $-0.57$ \\
RoBERTa & magnitude & 50 & 82.06 & 1.31 & 1.38 & $+1.37$ & $+1.26$ \\
RoBERTa & magnitude & 60 & 68.94 & 1.31--3.04 & 1.10--2.55 & $+2.94$ & $+2.96$ \\
RoBERTa & magnitude & 70 & 38.59 & 3.04 & 1.91 & $+0.61$ & $+0.95$ \\
\midrule
DistilBERT & wanda & 50 & 80.70 & 0.19 & 0.20 & $+0.22$ & $+1.11$ \\
DistilBERT & wanda & 60 & 78.83 & 0.19--0.68 & 0.16--0.57 & $+0.38$ & $+1.36$ \\
DistilBERT & wanda & 70 & 72.01 & 0.68 & 0.43 & $+0.73$ & $+1.36$ \\
BERT & wanda & 50 & 82.61 & 0.15 & 0.16 & $+0.15$ & $+0.50$ \\
BERT & wanda & 60 & 81.12 & 0.15--0.46 & 0.12--0.39 & $+0.23$ & $+0.51$ \\
BERT & wanda & 70 & 76.51 & 0.46 & 0.29 & $+0.73$ & $+0.97$ \\
RoBERTa & wanda & 50 & 85.02 & 0.27 & 0.28 & $+0.28$ & $+0.80$ \\
RoBERTa & wanda & 60 & 82.33 & 0.27--0.71 & 0.23--0.59 & $+0.38$ & $+0.74$ \\
RoBERTa & wanda & 70 & 75.25 & 0.71 & 0.45 & $+0.26$ & $+1.15$ \\
\bottomrule
\end{tabular}
\end{table*}
 \section{Second Follow-up: Residual-Only Dial}
\label{app:r2}

Table~\ref{tab:r2pool} gives the registered per-model analysis of the second follow-up (Section~\ref{sec:dial-r2}): for each seed, the mean contrast over the model's six configurations, with a 95\% $t$-interval over seeds. The Dial column pools the dial harm the same way over the same seeds (post hoc, descriptive); it is not directly comparable with $R_{\mathrm{res}}$, because the dial also removed weights from the attention-output and feed-forward-output matrices. In the dial, 0.57 to 0.59 of the isolate arm's removed weights lay on those four matrix types (mean 0.58 per model, last column); if the harm scaled with the number of removed weights, the dial harm times that share would be +0.68, +0.27, +0.76 points for DistilBERT, BERT and RoBERTa, against $R_{\mathrm{res}}$ of +0.53, +0.33, +0.80 (post hoc, descriptive). Averaged over the 18 configurations, $R_{\mathrm{res}}$ is +0.55 points. Table~\ref{tab:r2pairs} gives every contrast per configuration with its paired interval and its Holm-adjusted $p$-value within that contrast over the 18 configurations.

\begin{table*}[t]
\centering
\scriptsize
\setlength{\tabcolsep}{2.5pt}
\caption{Second follow-up, per model, points, mean [95\% $t$-interval over seeds] of each seed's mean over six configurations. $E_{\mathrm{res}}$ = near $-$ isolate (primary; called $E$ in the registration), $R_{\mathrm{res}}$ = placebo $-$ isolate, $N_{\mathrm{res}}$ = near placebo $-$ near, all on the residual-reading matrices only. Dial: placebo $-$ isolate of the registered dial, pooled the same way (post hoc). Share: mean share of the dial isolate arm's removed weights that lie on the four residual-reading matrices (post hoc). Values to three decimals, as printed by the verdict script. Registered verdict: $E$: ``no consistent sign, below 0.5''.}
\label{tab:r2pool}
\begin{tabular}{lrccccc}
\toprule
Model & Seeds & $E_{\mathrm{res}}$ & $R_{\mathrm{res}}$ & $N_{\mathrm{res}}$ & Dial & Share \\
\midrule
DistilBERT & 10 & +0.086 [$-$0.006, +0.178] & +0.527 [+0.002, +1.052] & +0.465 [$-$0.007, +0.937] & +1.173 [+0.333, +2.013] & 0.581 \\
BERT & 17 & +0.104 [$-$0.031, +0.238] & +0.326 [$-$0.002, +0.653] & +0.252 [$-$0.089, +0.593] & +0.465 [+0.123, +0.806] & 0.581 \\
RoBERTa & 17 & +0.168 [$-$0.077, +0.413] & +0.801 [+0.035, +1.568] & +0.434 [$-$0.182, +1.050] & +1.311 [+0.644, +1.977] & 0.581 \\
\bottomrule
\end{tabular}
\end{table*}

\begin{table*}[t]
\centering
\footnotesize
\setlength{\tabcolsep}{2.5pt}
\caption{Second follow-up per configuration, points, mean [95\% paired $t$-interval over seeds]; Holm-adjusted $p$ within each contrast over the 18 configurations in parentheses.}
\label{tab:r2pairs}
\begin{tabular}{llrccc}
\toprule
Model & Selector & $s$ (\%) & $E_{\mathrm{res}}$ & $R_{\mathrm{res}}$ & $N_{\mathrm{res}}$ \\
\midrule
DistilBERT & Magnitude & 50 & +0.09 [+0.01, +0.17] (0.42) & +0.57 [$-$0.01, +1.16] (0.48) & +0.47 [$-$0.11, +1.05] (0.89) \\
DistilBERT & Magnitude & 60 & +0.22 [+0.04, +0.40] (0.31) & +1.21 [+0.21, +2.20] (0.29) & +1.02 [+0.18, +1.87] (0.26) \\
DistilBERT & Magnitude & 70 & +0.00 [$-$0.14, +0.15] (1) & $-$0.59 [$-$1.41, +0.22] (0.81) & $-$0.53 [$-$1.32, +0.25] (0.9) \\
DistilBERT & Wanda & 50 & +0.01 [$-$0.06, +0.07] (1) & +0.52 [+0.14, +0.90] (0.2) & +0.50 [+0.14, +0.87] (0.21) \\
DistilBERT & Wanda & 60 & +0.09 [$-$0.01, +0.20] (0.97) & +0.67 [+0.10, +1.24] (0.32) & +0.61 [+0.11, +1.11] (0.26) \\
DistilBERT & Wanda & 70 & +0.10 [$-$0.03, +0.23] (1) & +0.78 [+0.10, +1.46] (0.32) & +0.72 [+0.15, +1.28] (0.25) \\
\midrule
BERT & Magnitude & 50 & +0.06 [+0.02, +0.10] (0.061) & +0.39 [+0.10, +0.69] (0.2) & +0.34 [+0.07, +0.60] (0.24) \\
BERT & Magnitude & 60 & +0.07 [$-$0.14, +0.28] (1) & +0.46 [$-$0.21, +1.12] (0.81) & +0.40 [$-$0.13, +0.93] (0.9) \\
BERT & Magnitude & 70 & +0.28 [$-$0.33, +0.88] (1) & +0.05 [$-$0.89, +1.00] (0.91) & $-$0.17 [$-$1.41, +1.06] (1) \\
BERT & Wanda & 50 & +0.01 [$-$0.04, +0.06] (1) & +0.30 [+0.09, +0.51] (0.12) & +0.28 [+0.09, +0.47] (0.12) \\
BERT & Wanda & 60 & +0.06 [+0.02, +0.11] (0.19) & +0.18 [$-$0.01, +0.36] (0.48) & +0.15 [$-$0.04, +0.33] (0.9) \\
BERT & Wanda & 70 & +0.14 [$-$0.02, +0.30] (0.97) & +0.57 [+0.10, +1.03] (0.28) & +0.52 [+0.12, +0.93] (0.21) \\
\midrule
RoBERTa & Magnitude & 50 & +0.13 [+0.03, +0.24] (0.28) & +0.53 [$-$0.08, +1.13] (0.58) & +0.41 [$-$0.23, +1.05] (0.9) \\
RoBERTa & Magnitude & 60 & +0.92 [$-$0.22, +2.07] (1) & +1.79 [$-$0.73, +4.32] (0.81) & +0.93 [$-$1.18, +3.03] (1) \\
RoBERTa & Magnitude & 70 & $-$0.27 [$-$1.18, +0.63] (1) & +1.32 [$-$0.76, +3.41] (0.81) & $-$0.15 [$-$1.88, +1.59] (1) \\
RoBERTa & Wanda & 50 & +0.03 [$-$0.04, +0.10] (1) & +0.12 [$-$0.15, +0.39] (0.81) & +0.18 [$-$0.06, +0.42] (0.9) \\
RoBERTa & Wanda & 60 & +0.03 [$-$0.07, +0.13] (1) & +0.43 [+0.14, +0.71] (0.1) & +0.47 [+0.25, +0.69] (0.0065) \\
RoBERTa & Wanda & 70 & +0.17 [$-$0.14, +0.47] (1) & +0.62 [+0.07, +1.17] (0.32) & +0.76 [+0.13, +1.39] (0.26) \\
\bottomrule
\end{tabular}
\end{table*}
 \section{Reproducing Wanda and SparseGPT}
\label{app:p1}

Before the dial we reproduced the published 50\%-sparsity results of Wanda~\citep{sun2023wanda} and
SparseGPT~\citep{frantar2022sparsegpt} with the authors' official code at pinned commits, on one H100 in float16:
C4~\citep{raffel2020t5} calibration (128 sequences), WikiText-2 perplexity, and on LLaMA-7B the mean zero-shot accuracy over seven tasks.
The language-model head is not pruned. The gate was fixed before any run on seed 0 alone: within 0.5 perplexity of the published value
and, on LLaMA-7B, within 1.0 zero-shot point. OPT-1.3B Wanda seed 0 missed it (gap $0.71$). After that miss, and before
any LLaMA-7B result, we amended the rule to the mean over calibration seeds 0, 1 and 2 with the same limits; OPT-1.3B
Wanda passes only under the amended rule, after the fact, and LLaMA-7B was the test of it. Table~\ref{tab:p1} shows every seed. On LLaMA-7B the SparseGPT row comes from
Wanda's port of SparseGPT, which produced the published LLaMA number.

\begin{table*}[t]
\centering
\small
\caption{Reproduction gate. Perplexity (WikiText-2) per calibration seed, mean, and published value; zero-shot mean
accuracy for LLaMA-7B in parentheses. Seeds whose gap to the published value exceeds 0.5 are marked $^\dagger$; the
gate is judged on the mean.}
\label{tab:p1}
\begin{tabular}{llcccc|c}
\toprule
Model & Method & Seed 0 & Seed 1 & Seed 2 & Mean & Published \\
\midrule
OPT-1.3B & dense & \multicolumn{3}{c}{$14.62$} & $14.62$ & $14.62$ \\
OPT-1.3B & Wanda & $18.41^\dagger$ & $18.60^\dagger$ & $19.12$ & $18.71$ & $19.12$ \\
OPT-1.3B & SparseGPT & $17.51$ & $18.05^\dagger$ & $17.83$ & $17.79$ & $17.46$ \\
\midrule
LLaMA-7B & dense & \multicolumn{3}{c}{$5.68$ ($60.00$)} & $5.68$ ($60.00$) & $5.68$ ($59.99$) \\
LLaMA-7B & Wanda & $7.25$ ($54.20$) & $7.25$ ($54.26$) & $7.28$ ($54.64$) & $7.26$ ($54.37$) & $7.26$ ($54.21$) \\
LLaMA-7B & SparseGPT & $7.20$ ($54.98$) & $7.27$ ($54.84$) & $7.35$ ($54.50$) & $7.28$ ($54.77$) & $7.22$ ($54.94$) \\
\bottomrule
\end{tabular}
\end{table*}

All gate means are inside their tolerances. Three single seeds are not: OPT-1.3B Wanda seeds 0 and 1 (gaps $-0.71$ and
$-0.52$) and OPT-1.3B SparseGPT seed 1 ($+0.59$).

\paragraph{Pilot cells promised by the registration.}
At 60\% sparsity over 5 seeds, the isolate arm's WikiText-2 perplexity relative to the placebo's (percent; positive means
isolate worse) was, at the 1\% and 5\% doses, $-24.3$ and $-10.8$ (OPT-1.3B, magnitude), $+7.1$ and $+219.8$ (OPT-1.3B,
Wanda), $-34.1$ and $+15.6$ (LLaMA-7B, magnitude), and $+12.8$ and $+37.2$ (LLaMA-7B, Wanda). These are description only;
the language models are not part of the verdict (Appendix~\ref{app:registration}, deviation (ii)).
 \section{Implementation and Reproducibility}
\label{app:impl}

\paragraph{Hardware.}
The registered dial and both follow-ups each ran on one NVIDIA H100 (PCIe): the dial's GPU instance for about \$195 of compute in all, the follow-up for about \$75 and the second follow-up for about \$60. Bit-identical reruns need the same GPU type: CPU and GPU break score ties differently.

\paragraph{Fixed masks.}
During fine-tuning the masks stay fixed: pruned weights are zeroed after every optimizer step, so neither gradients nor
optimizer state revive them.

\paragraph{Wanda calibration.}
Wanda scores use activation norms collected over calibration batches by forward hooks. The collector skips a batch whose
forward pass raises an exception and continues; each layer's score uses the activations it actually accumulated. The saved
runs record a fingerprint of the calibration inputs but not per-layer batch counts. Post hoc, on CPU, all 8 calibration
batches ran for one Wanda run each of DistilBERT, BERT and RoBERTa, the fingerprints match the stored ones, and the
recomputed scores reproduce each layer's stored mean removed score to within a relative $10^{-4}$, which a skipped batch would not allow. The hooks sum squared inputs over every token position, including padding:
calibration lines are padded to 128 tokens, so 37.5\% of the summed positions are padding for DistilBERT and BERT and
35.7\% for RoBERTa, whereas \citet{sun2023wanda} calibrate on unpadded C4 sequences at the model's full length. Post hoc, on CPU, recomputing the
norms over real tokens only leaves the per-row Wanda masks (before repair and dosing) sharing 94.0 to 97.0\% of their kept
weights with the masks as run, pooled over each model's body matrices at 50 to 70\% sparsity, and at least 84.4\% in
every matrix (lowest in layer 0); the number of input columns the masks empty changes from 6--594 to 10--588. Our
``Wanda'' is therefore Wanda with padded calibration; isolate and placebo are built from the same scores, so the comparison between them stays like for like, but its value, like the counts for Wanda's own masks in this paper, is for these scores.

\paragraph{Further departures from the registration.}
Besides the deviations in Section~\ref{sec:dial} and Appendix~\ref{app:registration}: (a) the registered consequence of a flip, edited in place after the data (deviation (v)), is quoted in both versions in Appendix~\ref{app:registration} and reported as registered, with its scope in Section~\ref{sec:dial}; (b) the registration asked us to treat the language-model pilot's heavy tail as a finding: in that pilot,
one OPT-1.3B Wanda seed is $+822\%$ against a median of $+61\%$, and one LLaMA-7B magnitude seed $+157\%$ against $+20\%$ (5\% dose); the encoders' per-seed harms are right-skewed (Section~\ref{sec:dial}), which we report as exploratory (not registered); (c) read as a rise at every dose, the dose condition would drop two qualifiers (Section~\ref{sec:limitations});
(d) the stop rules (c) and (d) of \texttt{flip.py} were added after the pilot summary existed and before the dial ran,
without changing the flip, no-effect or inconclusive conditions; (e) the registered lowest-scoring-columns variant was not run.

\paragraph{Protocol details.}
Checkpoints (pinned revisions in the archive):\hfill\break \texttt{typeform/distilbert-base-uncased-mnli},\hfill\break
\texttt{JeremiahZ/bert-base-uncased-mnli} and\hfill\break \texttt{JeremiahZ/roberta-base-mnli}. Recovery training: AdamW with
PyTorch defaults (weight decay 0.01), constant learning rate $2\times10^{-5}$, no warmup, batch 32, 3 epochs, dropout on,
inputs padded or truncated to 128 tokens; accuracy after the last epoch. The 1{,}000 training examples are a uniform draw per seed from the MNLI training split, not class-balanced (300 to 371 per class). The pooler of BERT, like DistilBERT's
pre-classifier and RoBERTa's classification dense layer, feeds only the classifier and stays dense. The group size is
$\max(1, \mathrm{round}(\text{dose} \times \text{columns}))$. Each registration text is the registration file at its tag, identified by its SHA-256:
\begin{itemize}
  \item dial: {\small\texttt{3813c171c36801cc\allowbreak 09ab8ac0af734647\allowbreak 0b7b3f7a73dd56a3\allowbreak 9e520c136ac07e9d}}
  \item follow-up: {\small\texttt{26aa487e83a6e210\allowbreak 2e64bb193424b4a9\allowbreak a86f86ae27d8c51a\allowbreak a19338ecc82d8778}}
  \item second follow-up: {\small\texttt{0b4e85575e532533\allowbreak ca3362edf4892931\allowbreak 56558efb24ae53e7\allowbreak dff4fb79d8933837}}
\end{itemize}
The archive ships all three tagged files after a scripted substitution of private tags, short commit hashes, and the repository, package and folder names (and, in the second follow-up's file, co-author names); nothing else differs. It also ships the current version of the file, which adds notes written after the runs.

\paragraph{Reproducibility archive.}
The supplementary archive contains the dial and both follow-ups' code (the dial code is the follow-up's version, which rebuilds the dial's 5\%-dose masks bit for bit), tests, the registration texts (with private tags and
commit hashes replaced by placeholders for review), exact checkpoint and dataset pins, a per-run CSV covering all
$5{,}079$ runs of the three studies (\texttt{data/runs.csv}), and \texttt{rebuild\_verdicts.py}, which rebuilds all three
verdict tables on CPU and checks the run grids, that the follow-up's reruns of the dial arms reproduce the dial's accuracies and training subsets exactly, and the second follow-up's validity conditions that the table records (dense accuracy and evaluation fingerprint, training subsets, zero stranded weights). From the archive alone a reader can rebuild
all three encoder verdicts, their paired intervals and the encoder accuracy tables; with \texttt{seed\_epoch\_checks.py} it also rebuilds the per-epoch harms of Table~\ref{tab:epochs} and the post-hoc seed checks. The scripts for Tables~\ref{tab:r1extra} and~\ref{tab:prerec} are not shipped, although \texttt{data/runs.csv} holds their inputs; the per-layer score-gap diagnostics, the mask-level checks of Appendix~\ref{app:posthoc} (the emptied and stranded columns of Table~\ref{tab:posthoc}, outlier columns, score ties, Wanda calibration padding, single-reader counts), the two-level bootstrap, and the reproduction runs of Appendix~\ref{app:p1} need masks, predictions or runs that are not shipped. In \texttt{summary.txt} the column
``mean d'' is isolate minus placebo, the opposite sign of the harm reported here; rerunning the fine-tuning needs a GPU and the pinned
checkpoints and datasets, and parts of the launcher refer to the private repository.
 \section{Registration Record}
\label{app:registration}

Section~\ref{sec:dial} summarizes each deviation from the dial's registration; this appendix gives them in full,
after a dated record of the study (Table~\ref{tab:chronology}; times from the repository's tags and the run records,
which are ours, so the record rests on our account; the hosting service's push timestamps can be shown to the action
editor).

\begin{table*}[t]
\centering
\footnotesize
\setlength{\tabcolsep}{4pt}
\caption{Dated record of the registrations and the three studies (UTC unless marked EST).}
\label{tab:chronology}
\begin{tabular}{lp{0.74\textwidth}}
\toprule
Date & Event \\
\midrule
2026-11-04 & Registration tags (dial protocol and amendment 1); the 1-point margin had been in the registration text for more than a day. Pilot (seeds 0--4, 315 runs) starts 02:00. \\
2026-11-04 04:27--05:53 & Pilot paused after 223 runs; Amendment 1 (repair never restores an exact-zero weight while a nonzero one can be used) tagged 05:30; pilot resumes 05:53 and ends 11:55, so 223 of its 315 runs used the pre-amendment repair. \\
2026-11-04 & \texttt{flip.py} committed 87 s after the pilot summary is pushed; its hash had been recorded 6.5 h earlier. Only the pilot's sizing lines and positive controls are read. \\
2026-11-04 10:30 EST & Tag \texttt{-p3}: the dial starts at the registered sizes (RoBERTa 137 seeds). \\
2026-11-04 16:14 EST & Tag \texttt{-p3b}: RoBERTa cut to 17 seeds for cost, after 133 RoBERTa runs and before any dial result is read. \\
2026-11-06 01:58 & Last of 2{,}661 dial runs; registered verdict \emph{flip}. \\
2026-11-07 & Rule text edited in place: the rule line's literal sign corrected to the registered definition of harm (code unchanged). \\
2026-11-17 & Rule text edited in place: dose wording, language-model harm, sample-size wording and the registered consequence of a flip. \\
2026-11-17 21:04 EST & Follow-up registration tags (\texttt{-r1-20261117}, \texttt{...b}), after the dial verdict. \\
2026-11-18 02:19--20:08 & Follow-up runs (1{,}341); post-run printer tag 2026-11-19 00:21 (labels unchanged). \\
2026-11-19 & Rule text in the project record replaced in place, after the follow-up. \\
2026-11-24 19:38 EST & Second follow-up registration tag (\texttt{-r2-20261124}), after both earlier studies; spend approval note tagged 19:40 EST, no rule or code change. \\
2026-11-25 00:58--14:53 & Second follow-up runs (1{,}077). \\
\bottomrule
\end{tabular}
\end{table*}

\paragraph{Deviations, stated in full.}
(i) The registered sizes, from $n = 17(\mathrm{sd}/\delta)^2$ with the pilot's largest paired sd and the margin $\delta = 1$
(the registration states the formula without a derivation; the factor $17 \approx (2t_{0.975})^2$ targets an expected 95\% half-width of half the margin at about 26 seeds; at 10 and 17 seeds the factor would be 20.5 and 18.0), were DistilBERT 10, BERT 17 and RoBERTa 137 seeds. DistilBERT (seeds 5--14) and BERT (seeds 5--21) ran at their registered sizes; seeds 0--4 were the pilot. RoBERTa was cut to 17 (seeds 5--21) for cost after collection had begun (133 RoBERTa runs
had finished) and before any dial result was read; only file counts, run times and error counts had been checked, so
RoBERTa's intervals are wide; as the registration noted at the cut, RoBERTa is underpowered and could no longer support \emph{no effect}. At the achieved precision \emph{no effect} was unreachable: five configurations (DistilBERT magnitude at 60 and 70\%, BERT magnitude at 70\%, RoBERTa magnitude at 60 and 70\%) have 95\% half-widths above 1 point, so the rule could return only flip or inconclusive. The pilot's five seeds underestimated the spread: the achieved 95\% half-widths range from
0.20 to 2.16 points and meet that implied 0.5-point half-width, which the registration did not state as a target, on 7 of 18 configurations (DistilBERT 1, BERT 4, RoBERTa 2); at the
dial's paired sds at the 5\% dose the formula asks for 35, 24 and 94 seeds (root-mean-square sd; 103, 85 and 301 at each model's largest; the summary file's 88 for BERT uses the largest sd over all doses), against 10, 17 and 17 run. (ii) The two LLMs (OPT-1.3B, LLaMA-7B) were dropped before this test: with the pilot's
paired spreads of 338\% and 91\% of perplexity against a 2\% margin, the registered sample size was 486{,}356 and
35{,}008 seeds per configuration, about \$2.9M of compute. They are not part of this verdict; the pilot cells the registration promised as description are in
Appendix~\ref{app:p1}. (iii) The rule offers several chances to flip (three sparsities, two
selectors, two of three models); the registration disclosed this and chose not to correct for it. (iv) A log containing one model's per-configuration summary was pushed to the private repository before we committed the
note recording which outputs had been read; we did not read it, which only we can attest.
(v) The registration is self-timestamped: its texts are dated tags in a private repository, so their timing rests on
our account (Appendix~\ref{app:impl} gives their SHA-256), and the push timestamps kept by the hosting service, which we do not control, can be shown to the action editor. The script that applies the rule, \texttt{flip.py}, was first
committed 87 seconds after the box pushed the pilot summary (it holds per-configuration pilot means at 60\% sparsity, seeds 0--4; only its sizing lines and positive controls were read). The file had been written, and its
hash recorded, 6.5 hours earlier; the committed file has that hash; the version that judged the dial adds only the stop rules (c) and (d), committed after the pilot summary and before the dial (Appendix~\ref{app:impl}); the 1-point margin had been in the registration for
more than a day before the first pilot run; and no threshold changed afterwards. After the dial ran, the script gained only duplicate- and planned-run checks (the last, made while preparing this version, compares the run files with the registered plan rather than only their count), which leave the stored verdict unchanged, and the registration's rule text was edited in place, without the dated amendment its own rules require: on 2026-11-07 to replace the rule line's literal ``isolate minus placebo'' with placebo minus isolate accuracy (and the matching perplexity sign for the language models). That is the sign \texttt{flip.py} and the registration's own definition of harm (``lower accuracy \ldots\ for isolate than placebo'') already used in the tagged dial registration of 2026-11-04, both written after the pilot and before the dial's first run, so the verdict that the registered code computes is unchanged; read literally, the old rule line would have reversed the sign of every harm; and on 2026-11-17 to replace ``seed-mean harm rises from the lowest nonzero dose to the 5\% dose'' with the code's endpoint comparison, adding ``Intermediate doses are not required to rise'' (Section~\ref{sec:limitations} gives the stricter reading), define the language-model harm as a relative perplexity change, reword the sample-size rule, and replace the registered consequence of a flip, ``the paper says isolation matters in that regime'', with ``the verdict is flip. It does not mean isolation matters in general'', and, outside the rule text, to restate the per-configuration summary file's mean difference as isolate minus placebo, the negation of the harm (the follow-up's registration carries the edited text; the dial's keeps the original; the same rule text in the project record, which the registration cites as the source of its rules, was replaced in place on 2026-11-19, after the follow-up ran). Under the registered consequence, the flip means that isolation as this arm implements it, emptying residual-read columns and removing 5\% of value dimensions and intermediate neurons, matters in the regime tested (three MNLI encoders, 50--70\% sparsity, this recovery); Section~\ref{sec:dial-r1} argues that emptying by itself is not shown. Further departures are listed in Appendix~\ref{app:impl}. (vi) The dial loaded MNLI
without a pinned dataset revision; the follow-up pinned it, and its reruns of the dial arms reproduced the dial's
training-subset indices and accuracies bit for bit, which is consistent with the dial having used the same data (the dial did not record content hashes of its training subsets; the follow-up did). (vii) On Wanda the placebo matches removal scores within each row, which cannot match an outlier input column (outlier features of the kind described by \citet{dettmers2022llmint8} and \citet{sun2024massive}). The
relative gap between the placebo's and the isolate arm's removed scores averages $-0.55\%$ over layers at the 5\% dose,
is $-3.5\%$ in the worst layer averaged over seeds, and $-42.4\%$ in the worst layer of any run ($-47.8\%$ at the 0.5\%
dose); a negative gap means the placebo removes lower-scoring weights, which favors a positive harm. On magnitude the gap
is at most $1.6\%$ per layer at the 5\% dose. A matrix-wide match, tried after the dial, cut the mean gap but concentrated the placebo's
removals in single columns; it was rejected before the follow-up, and the registration reports only its worst layer
($-2.2\%$). (viii) The positive control zeroes the classifier head, which forces a
constant prediction whatever the body mask; it checks the pipeline, not the test's sensitivity to body pruning.

\paragraph{Follow-up: deviations and post-hoc steps.}
The dial is the sole confirmatory registered test; the follow-up was registered after the dial's verdict was known, to test whether the stranded upstream rows or the concentration of removals in the chosen columns accounts for the dial's harm (Section~\ref{sec:dial-r1}), and is post hoc relative to the dial. After the run the verdict script gained a planned-run check and printed caveats; its decision rules are unchanged and the pre-run code prints the same labels. The registration fixed one headline sentence per label, to be used as written; we quote the $U$, $N$ and $E$ sentences and qualify each, because the near arm's single-weight reading of upstream rows (near-stranding, Section~\ref{sec:dial-r1}) and the identities $S = R - U$ and $E = (\text{near}-\text{isolate}) - S$ were recognized only after the run. The supplementary archive ships the dial code, registration text, a per-run table of all 5{,}079 runs of the three studies (\texttt{data/runs.csv}) and a verification script (\texttt{rebuild\_verdicts.py}) that rebuilds all three verdicts on CPU and checks the run grids and the bit-identical reruns.

\paragraph{Second follow-up: registration and disclosures.}
The second follow-up (Section~\ref{sec:dial-r2}) was registered on 2026-11-24, after the dial and the first follow-up had run and after their readings were written; it is post hoc relative to both. Its registration fixed the arms, the primary contrast $E$, the per-model pooled analysis, both labels with the 0.5-point margin, the secondary contrasts without labels, the validity checks and the plan of 1{,}077 runs before any of its GPU runs. Its power was set from the first follow-up's near minus isolate contrast (expected per-model 95\% half-widths 0.14, 0.15 and 0.31 points), so the size label ``below 0.5'' was reachable if the effect is near zero. Before registration, to check the pipeline on real weights, one configuration was run on CPU (DistilBERT, magnitude, 50\%, seed 5, isolate and near arms); its two fine-tuned accuracies were seen (77.63 and 77.62), one seed of one of 18 configurations; these runs are not part of the study. The verdict was computed by the registered script on the GPU instance and recomputed on a second machine from the copied runs with identical output. No rule, threshold or code path changed after registration. An internal project decision of 2026-11-19 had been to run no further GPU study, to limit forking paths; the second follow-up was run against that decision, with the co-author who provides the compute approving the spend in a dated note tagged before the first GPU run.
  
\end{document}